\documentclass[11pt]{article}

\usepackage[preprint]{acl}

\usepackage{times}
\usepackage{latexsym}
\usepackage[T1]{fontenc}
\usepackage[utf8]{inputenc}
\usepackage{inconsolata}
\usepackage{url}
\usepackage{booktabs}
\usepackage{amsfonts}
\usepackage{amsmath}
\usepackage{amssymb}
\usepackage{nicefrac}
\usepackage{microtype}
\usepackage{xcolor}
\usepackage{array}
\usepackage{enumitem}
\setlist[enumerate]{leftmargin=*, itemsep=2pt, topsep=3pt}
\usepackage{graphicx}
\usepackage{wrapfig}
\usepackage{placeins}
\usepackage{needspace}
\usepackage{multirow}
\usepackage{makecell}
\usepackage[capitalize,noabbrev]{cleveref}
\usepackage{tabularx}
\usepackage{colortbl}
\definecolor{sectiongrey}{gray}{0.92}
\definecolor{better}{HTML}{D5ECD4}
\definecolor{worse}{HTML}{F6D3CE}
\definecolor{partly}{HTML}{FBEBC5}
\newcommand{\design}[1]{\textbf{#1}}
\usepackage[most]{tcolorbox}
\newtcolorbox[auto counter]{promptcard}[2][]{enhanced, colback=black!2, colframe=black!60, coltitle=white,
  fonttitle=\bfseries\footnotesize, title={Prompt~\thetcbcounter: #2}, boxrule=0.5pt, arc=1.5pt,
  left=4pt, right=4pt, top=3pt, bottom=3pt, fontupper=\footnotesize, before upper={\setlength{\parskip}{1.5pt}}, before skip=6pt, after skip=8pt, #1}
\newcommand{\ph}[1]{\textit{$\langle$#1$\rangle$}}
\newcommand{\phead}[1]{\par\smallskip{\scriptsize\bfseries #1}\par}
\newcommand{\pskip}{\textit{[\ldots]}}

\renewcommand{\textfraction}{0.05}

\renewcommand{\dbltopfraction}{0.95}

\renewcommand{\arraystretch}{0.96}
\title{Second Opinions or Echoes? \\Measuring Shared Errors Across LLM Peer Review Stages}

\author{%
  Yuxiang Wei\textsuperscript{1,*}\quad
  Sherry Ruan\textsuperscript{2,*}\quad
  Liwei Jiang\textsuperscript{3}\quad
  Qizhen Lan\textsuperscript{4}\quad
  Jonas Mueller\textsuperscript{2}\\[4pt]
  \normalsize\textsuperscript{1}Georgia Institute of Technology\quad
  \textsuperscript{2}Handshake AI\quad
  \textsuperscript{3}University of Washington \\
  \normalsize\textsuperscript{4}University of Texas Health Science Center at Houston\\[3pt]
  \small\textsuperscript{*}Equal contribution\\[6pt]
  \small\textbf{Project page:} \href{https://yuxiangwei0808.github.io/llm-review-panels/}{\texttt{yuxiangwei0808.github.io/llm-review-panels}}
}

\begin{document}

\maketitle

\begin{abstract}
Peer review committees rely on independent reviewers to catch distinct weaknesses and correct one another.
Across 1,404 submissions to six machine learning conferences (2021--2025), we benchmark panels of up to eight LLMs from distinct model families against recorded human judgments across independent review, rebuttal, discussion, and area chair decisions. Individual LLMs agree with human ratings as well as other humans. Yet eight LLMs score papers only as well as 2.4--3.0 humans. Even pooled, they miss 33--47\% of human-raised weaknesses, including decisive flaws repeated by area chairs, and their scoring errors are two to four times more correlated than human reviewers', reflecting shared cross-family bias rather than noise. Through rebuttal, discussion, and area chair decisions, both in isolated stages and in a continuous four-stage cycle, reviewers conform and their shared errors persist.
We test six remedies, including diversifying models, supplying missed or area-chair-cited weaknesses, and restricting discussion. None restores independent judgment or improves paper rankings. Instead, interventions lower scores indiscriminately across overrated and underrated papers. While LLM reviews can help surface candidate concerns, we caution against relying on autonomous LLM panels to score or decide papers. We release our review traces, code, and human annotations. 

\end{abstract}

\section{Introduction}
\label{sec:intro}

\begin{figure}[t]
  \centering
  \includegraphics[width=0.85\columnwidth]{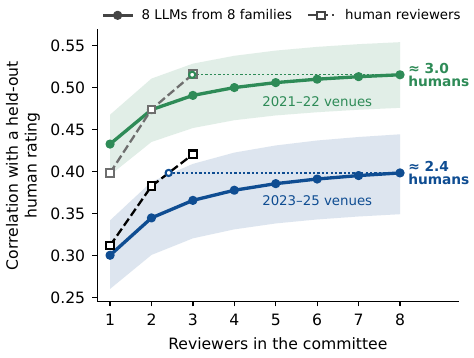}
  \caption{\textbf{Scaling LLM reviewers yields diminishing returns compared to human reviewers.} Correlation of panel mean scores with held-out human ratings as panel size increases, pooling venues from 2021--2022 (green) and 2023--2025 (blue). While a single LLM matches an individual human reviewer, each additional LLM adds less value: eight LLMs provide the effective scoring power of only 3.0 humans on earlier venues and 2.4 on recent venues. Venue-specific gains appear in Table~\ref{tab:scaling}. Shaded bands indicate 95\% confidence intervals.}
  \label{fig:teaser}
\end{figure}

Peer review relies on multiple reviewers to identify distinct flaws and correct individual errors through discussion. Because a committee's judgment depends on its members' errors being uncorrelated \citep{lorenz2011social}, academic venues solicit independent reviews. As paper submissions outpace the reviewer pool \citep{liang2024can}, venues have begun piloting LLM reviewers \citep{biswas2026aaai}. The natural next step is to convene multi-model panels, mirroring the LLM juries used in automated evaluation \citep{verga2024replacing}.  Whether a panel of LLM reviewers provides the benefits of a review committee remains an open question.

We test whether LLM review panels preserve independent errors and correction through discussion. LLM judges make correlated errors and provide fewer independent votes than their panel sizes suggest \citep{kohli2026nine,li2026judges,kim2025correlated}, and debating models often converge without improving accuracy \citep{choi2025debate,hao2026flips}. These findings come from fixed-form tasks such as classification and multiple choice.

Work on LLM peer review evaluates individual reviewers \citep{liang2024can,li2026reviewer,zurawicki2026praib,fichtl2026aiassisted,baumann2026stop}, builds end-to-end review agents \citep{lu2024aiscientist,darcy2024marg}, or annotates criticism quality and textual overlap between AI and human initial reviews \citep{kim2026limits}. For multi-model panels, \citet{jin2024agentreview} simulated discussions among single-model personas without human or re-prompting controls, \citet{douven2026refereeing} evaluated accept/reject alignment of heterogeneous panels primarily under batch ranking without human rating baselines or rebuttals, and \citet{gans2026designing} analyzed shared blind spots theoretically. Moving beyond initial-review overlap and batch selection, we audit all four single-paper stages across eight model families against human committees and plain-revision controls, quantify cross-family scoring-error correlation, and diagnose why intuitive remedies fail (Appendix~\ref{app:related}).

\begin{figure*}[t]
  \centering
  \includegraphics[width=\textwidth]{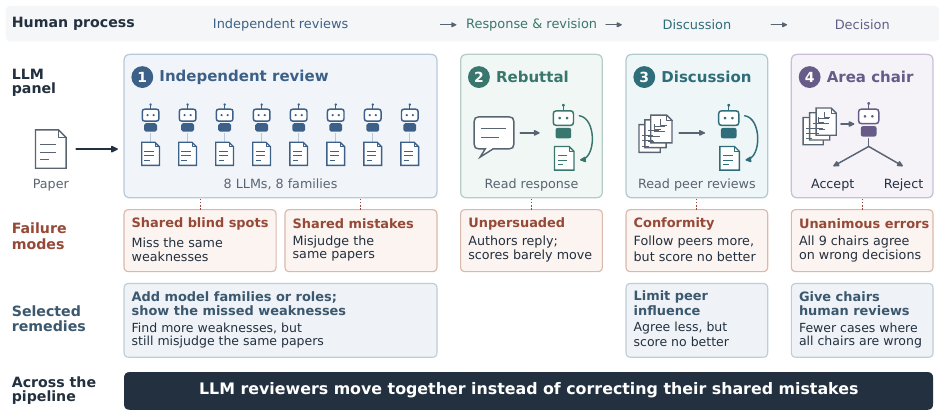}
  \caption[LLM review panels share mistakes that later stages do not correct]{\textbf{LLM review panels exhibit shared errors that subsequent stages fail to correct.}
\textit{LLM panel:} The four stages of peer review evaluated across eight LLMs from distinct model families, benchmarked against real human reviews. After Stage 1, a single icon represents the aggregate panel. Rebuttals and discussions are evaluated primarily in parallel experiments starting from identical initial reviews, and we additionally evaluate a continuous four-stage cycle on ICLR 2022 and 2025 (Section~\ref{sec:ac}, Appendix~\ref{app:ac}).
\textit{Failure modes:} Specific breakdowns at each review stage relative to human baselines. LLM area chairs evaluate submissions independently.
\textit{Selected remedies} (Section~\ref{sec:remedies}): Summary of interventions testing what improved and what remained uncorrected.}
  \label{fig:pipeline}
\end{figure*}

We evaluate panels of eight LLMs from eight distinct model families on 1,404 submissions from six major venues. Three venues predate the widespread use of LLMs (ICLR 2021, ICLR 2022, NeurIPS 2022) and three are contemporary conferences (NeurIPS 2023, ICLR 2025, ICML 2025). We benchmark independent review, author rebuttal, reviewer discussion, and the area chair (AC) decision against the human process recorded on OpenReview (Figure~\ref{fig:pipeline}). An individual LLM scores papers as accurately as a single human reviewer when measured via correlation with held-out human ratings (Kimi K3 is the strongest; Table~\ref{tab:leaderboard}). Yet adding seven LLMs yields less scoring improvement than adding just two humans (Figure~\ref{fig:teaser}, Table~\ref{tab:scaling}).

\begin{table}[t]
\centering\small
\setlength{\tabcolsep}{4pt}
\begin{tabular}{@{}lccc@{}}
\toprule
 & \multicolumn{2}{c}{\textbf{Gain}} & \textbf{LLMs vs.} \\
\cmidrule(lr){2-3}
\textbf{Venue} & \textbf{+2 humans} & \textbf{+7 LLMs} & \textbf{humans} \\
\midrule
\multicolumn{4}{@{}l}{\emph{Before ChatGPT}} \\
ICLR 2021 & +0.12 & +0.07 & 58\%$^{*}$ \\
ICLR 2022 & +0.12 & +0.10 & 89\% \\
NeurIPS 2022 & +0.11 & +0.07 & 61\%$^{*}$ \\
\midrule
\multicolumn{4}{@{}l}{\emph{After ChatGPT}} \\
NeurIPS 2023 & +0.11 & +0.08 & 75\%$^{*}$ \\
ICLR 2025 & +0.11 & +0.09 & 82\%$^{*}$ \\
ICML 2025 & +0.10 & +0.11 & 111\% \\
\bottomrule
\end{tabular}
\caption{\textbf{Seven additional LLMs yield smaller scoring gains than two additional humans across five of six venues.} Gain in Pearson correlation with held-out human ratings when scaling from one reviewer to either three humans or eight LLMs. \emph{LLMs vs.\ humans} denotes the LLM gain as a percentage of the human gain. Table~\ref{tab:levels} gives the correlations. $^{*}$Significant difference at $p < 0.05$}
\label{tab:scaling}
\end{table}

To see why the panel falls short, we trace its performance across the four stages of peer review and find that \textbf{its members miss the same weaknesses and misjudge the same papers, errors that persist through later stages} (Section~\ref{sec:fail}). During independent review, eight diverse models collectively overlook 33--47\% of human-identified weaknesses (confirmed by human annotators), including core scientific rigor flaws and decisive weaknesses repeated by area chairs. Furthermore, LLMs misjudge the same papers, producing scoring errors two to four times more correlated than those of human reviewers, a gap that persists after measurement-error correction and reflects shared cross-family bias rather than sampling noise. During rebuttal, reviewers' scores do not improve after reading either authentic author responses or simulated replies targeted to each LLM's own review. During discussion, models conform, halving their score spread and sharply raising error correlation without improving accuracy, far beyond human committee convergence. At the decision stage, LLM area chairs also err together: all nine make the same wrong decision roughly twice as often on panel reviews as on human reviews (11\% vs.\ 6\%), and unanimous errors peak when all four stages are chained into a continuous four-stage cycle.

We next evaluate intuitive remedies targeting \emph{who} sits on the panel (increasing model diversity, assigning specialized reviewer roles), \emph{what} reviewers read (feeding back missed or area-chair-cited weaknesses), and \emph{how} reviewers interact (masking peer scores and verdicts, prompting for independence) (Section~\ref{sec:remedies}). Adding more model families improves scoring largely through stronger individual models, while reviewers' errors become more correlated. Specialized roles and weakness notes expand the breadth of written critiques but lower scores indiscriminately across overrated and underrated papers alike, leaving score correlation and rankings unimproved (Section~\ref{sec:mechanism}). Restricting discussion removes only part of the rise in error correlation, so only skipping discussion keeps panel judgments independent.

These failures share one pattern: \textbf{LLM reviewers move together and their shared errors persist.} Because individual-reviewer performance alone does not capture this pattern, our study extends the evaluation of LLM peer review to collective judgment across the review process. These results inform four panel-design guidelines (Section~\ref{sec:guidelines}). We release our review traces, code, and human annotations to support comparisons of future models and review protocols against human committees.

\section{Setup}
\label{sec:setup}

\paragraph{Review process.} We follow the four stages of an ICLR-style review pipeline (Figure~\ref{fig:pipeline}). In \emph{independent review}, each panel member reads the paper and writes a review with a score in isolation. In \emph{rebuttal}, reviewers read the authors' response and may revise their evaluations. In \emph{discussion}, reviewers read their peers' first reviews and scores once and may adjust their assessments. At the \emph{area chair} stage, an LLM evaluates all reviews and renders an accept/reject decision. To isolate each stage's marginal effect against a common baseline, we evaluate downstream stages primarily in separate experiments starting from identical initial reviews. To test how errors compound end to end, we also evaluate two-stage chains and a \emph{continuous four-stage cycle} (initial review $\to$ targeted reply to each LLM's review $\to$ reviewer revision $\to$ discussion with all revised reviews and replies visible $\to$ nine LLM area chairs) on ICLR 2022 and ICLR 2025 (Section~\ref{sec:ac}, Appendix~\ref{app:ac}).

\paragraph{Venues.} We evaluate six venues independently: three pre-ChatGPT (2021--2022) venues whose human reviews were all written before ChatGPT's public release (ICLR 2021 [296 submissions], ICLR 2022 [225], NeurIPS 2022 [183]), and three post-ChatGPT (2023--2025) venues (NeurIPS 2023 [200], ICLR 2025 [300], ICML 2025 [200]). Submissions balance accepted and rejected papers (Appendix~\ref{app:setup}).

To reconcile differing rating scales across venues, we normalize scores to $[0, 1]$ when comparing across venues and report score changes on a 1--10 scale.

\paragraph{Panel.} The panel comprises eight LLMs from eight distinct model families: GPT-5.6 Terra, Gemini 3.1 Pro, Claude Sonnet 5, DeepSeek V4 Flash, GLM-5.2, Qwen3.8, Grok 4.7, and Kimi K3. Each model writes one review per paper. Implementation details for the LLM area chairs appear in Appendix~\ref{app:ac}.

\paragraph{What we measure.} Peer review has no ground truth, so we evaluate the panel as a predictor of the recorded human process: an error is a deviation from the human ratings, or an accept or reject decision that differs from the venue's official outcome.
\begin{itemize}[leftmargin=*,itemsep=0pt,topsep=1pt]
\item \textbf{Gain from more reviewers.} For submissions with at least four human ratings, we evaluate scaling efficiency by holding out one human reviewer and computing the Pearson correlation, across submissions, between their rating and the mean score of either a human committee (drawn from the remaining reviewers) or an LLM panel. The \emph{gain} reflects the increase in correlation as human committees expand from one to three reviewers, or LLM panels from one to eight models. Because the held-out reviewer is excluded from both groups, their rating provides an independent benchmark, capturing how effectively error cancellation improves agreement with an independent expert rating. Appendix~\ref{sec:robustness} replicates this analysis using pre-discussion ratings.
\item {\textbf{Scoring.} \emph{Score correlation} is the Pearson correlation between the panel's mean score and the mean human rating across papers within a venue; it is unaffected by how lenient the panel is or how widely it spreads its scores. \emph{Panel error} is the mean absolute gap between the two.}
\item {\textbf{Shared errors.} \emph{Error correlation} is the mean pairwise correlation between models' errors, their deviations from the mean human rating after calibrating for leniency and scale use (Appendix~\ref{app:setup}); 0 denotes uncorrelated errors and 1 a perfect positive linear relationship between errors. \emph{Miss rate} is the share of human-raised weaknesses that no panel member raises, judged by an LLM that agrees substantially with two human annotators (Appendix~\ref{app:annotation}).}
\item {\textbf{Decisions.} \emph{Decision AUROC} measures how well the panel's mean score separates accepted from rejected papers, and \emph{unanimous errors} is the share of papers on which all nine LLM area chairs reach the wrong accept or reject decision relative to the venue's official outcome.}
\end{itemize}

\paragraph{Controls.} Because LLMs often shift scores simply upon being re-prompted, any score revision (after rebuttal, discussion, or experimental intervention) is benchmarked against a \emph{plain-revision control}, in which the model re-evaluates the paper without new information. Only score adjustments beyond this baseline are attributed to the effect of the rebuttal, discussion, or remedy. Experimental conditions that generate new reviews or decisions use dedicated comparisons, detailed alongside reviewer inputs in Table~\ref{tab:conditions}.

\section{Where LLM review panels fail}
\label{sec:fail}

\begin{figure*}[t]
\centering
\includegraphics[width=\textwidth]{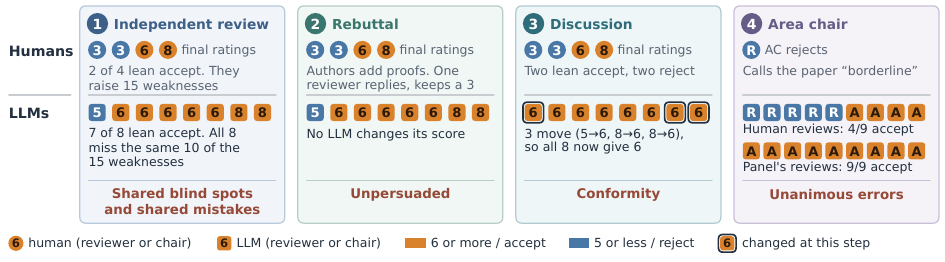}
\caption[One rejected ICLR 2022 submission across the four review stages]{\textbf{Case study: Shared panel errors persist through every review stage on a rejected ICLR 2022 submission.} Circles denote final ratings recorded on OpenReview. Rebuttal and discussion are evaluated in parallel experiments starting from identical initial LLM reviews. Nine LLM area chairs evaluate either human reviews or panel reviews. All nine mistakenly accept the submission when conditioned on panel reviews (both pre- and post-discussion), whereas a majority correctly reject it when reading human reviews. Among submissions where all nine chairs err on panel reviews and a majority decides correctly on human reviews, this paper lies nearest to the venue median across all stages.}
\label{fig:case}
\end{figure*}

A committee provides collective value only if its members identify distinct weaknesses, make uncorrelated errors, and resolve disagreements through deliberation. LLM review panels fail on all three counts. Figure~\ref{fig:case} illustrates this breakdown for a representative submission across all four review stages. Below, we show that these failure modes hold across venues.

\subsection{Independent review: shared blind spots and shared mistakes}
\label{sec:independent}

\begin{figure}[t]
  \centering
  \includegraphics[width=0.85\columnwidth]{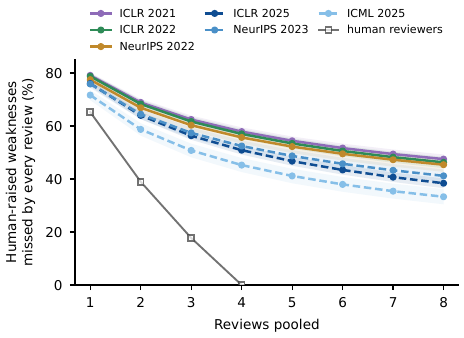}
   \caption{\textbf{Pooling eight LLM reviews still misses 33--47\% of human-raised weaknesses.} Miss rate denotes the fraction of human-identified weaknesses absent from all pooled reviews. Because the reference set comprises the paper's own human reviews (reaching 0\% at four reviewers by construction), LLM-exclusive points receive no credit. Appendix~\ref{sec:robustness} provides a held-out reference comparison. Solid lines denote 2021--2022 venues and dashed lines 2023--2025 venues. The human curve represents the cross-venue mean ($\le 3$ percentage point variation across venues). Shaded bands denote 95\% bootstrap intervals.}
  \label{fig:evidence}
\end{figure}

\paragraph{Shared blind spots across models.} Different LLMs identify largely identical subsets of flaws: across all six venues, the eight-model panel still misses 33--47\% of human-raised weaknesses (Figure~\ref{fig:evidence}, Table~\ref{tab:missrate}). Crucially, these overlooked flaws are not merely superficial presentation issues: 27--40\% directly concern core scientific rigor, such as methodological validity and empirical soundness, and blind spots reach the decisive weaknesses that drive acceptance decisions. Across all six venues (judged by three LLMs), eight pooled LLM reviews still miss 19\% of weaknesses directly repeated by the area chair in the meta-review (vs.\ 47\% of other weaknesses), and a single LLM misses 60\% (vs.\ 80\%; Table~\ref{tab:missed-kind}). Held-out evaluation on ICLR 2022 confirms the same plateau: while one to three LLMs miss slightly fewer weaknesses of a held-out human reviewer than equally sized human committees (59\% vs.\ 62\% at three), even 24 pooled LLM reviews still miss 31\% (Appendix~\ref{sec:robustness}).

\paragraph{Correlated scoring errors.} LLMs consistently over- and underrate the same submissions. Using a shared leave-two-out human reference, pairwise error correlation across models ranges from 0.36 to 0.62 across all six venues, two to four times higher than between pairs of human reviewers (Table~\ref{tab:humanbaseline}, Appendix~\ref{app:humanbaseline}). Three checks show this reflects systematic cross-family bias rather than measurement noise or stochastic generation:
\begin{itemize}[leftmargin=*,itemsep=1pt,topsep=2pt]
\item \emph{Not human reference noise:} Two LLMs' scores agree with each other far more than two humans' scores do (0.44--0.75 vs.\ 0.22--0.44), exceeding the agreement predicted from their human accuracy by 0.11--0.28 (Appendix~\ref{app:whyless}). Applying classical test-theory measurement-error correction removes reference noise completely, reducing the six-venue mean human error correlation from 0.19 to 0.00 while leaving the noise-free latent LLM error correlation at 0.34, widening the LLM--human gap (+0.34 vs.\ +0.32; Table~\ref{tab:humanbaseline}). Moreover, averaging 1, 2, or 3 human ratings into the reference strictly increases the LLM-to-human ratio (2.7$\times \to$ 3.2$\times \to$ 3.7$\times$) while leaving the absolute gap unchanged, showing that the reported two-to-fourfold ratio is conservative (Appendix~\ref{app:humanbaseline}).
\item \emph{Shared cross-family bias over sampling noise:} Across independent reruns at temperature 1.0, individual LLMs are stable rather than noisy, with a within-model error correlation of 0.64 at first review. Yet two different model families already reach 75\% of that self-consistency (0.48; Table~\ref{tab:within-vs-cross}). Adding model families therefore provides little more independence than rerunning one model.
\item \emph{Not just textual blind spots:} When models are prompted to score complete human-written reviews containing every human- and AC-raised flaw, their scoring errors remain nearly as correlated as when scoring their own reviews (0.53 vs.\ 0.57; Appendix~\ref{sec:robustness}).
\end{itemize}

\paragraph{Diminishing returns from scaling LLMs.} Because LLM evaluations are heavily correlated (Table~\ref{tab:whyless}), aggregating multiple models yields rapidly diminishing returns. On five of the six venues, expanding a panel by seven LLMs improves correlation with held-out human ratings less than adding just two human reviewers (Table~\ref{tab:scaling}), bounding the theoretical ceiling of an arbitrarily large LLM committee (Table~\ref{tab:whyless}). The shortfall holds when human reviewers are scored before discussion (Appendix~\ref{sec:robustness}).

\subsection{Rebuttal and discussion: convergence without correction}
\label{sec:discussion}

\paragraph{Rebuttals change scores without improving them.} Author responses change 8--13\% of individual reviewer ratings, against 3--4\% in a plain revision, but do not improve score correlation, and decision AUROC drops on 2023--25 venues (Table~\ref{tab:rebuttal}). Because conference authors never saw our LLM reviews, evaluating a reply targeted to each LLM's own review requires a model-generated response, which risks inheriting the same LLM biases we measure. We therefore use authentic author responses as our primary condition across all six venues and validate against simulated targeted replies (written by GPT-5.1 from the paper and real author response only) on both pre-ChatGPT (ICLR 2022) and post-ChatGPT (ICLR 2025) venues. Targeted replies closely mirror authentic responses in score-change rate (ICLR 2022: 16\% vs.\ 10\%; ICLR 2025: 12\% vs.\ 10\%), leave decision AUROC unchanged (ICLR 2025: 0.816 vs.\ 0.814), and pooled across both venues leave score correlation and AUROC unchanged (Tables~\ref{tab:rebuttal} and~\ref{tab:full-cycle-panel}).

\paragraph{Discussion induces conformity without improving accuracy.} When reviewers read peer reviews and scores, 32--46\% adjust their ratings (compared to only 2--4\% in a plain revision), halving the spread of scores across members (Table~\ref{tab:discussion}). This convergence reflects superficial \emph{conformity}, far stronger than in human committees. On the exact same ICLR 2021 and 2025 submissions, human reviewers retain 90\% of their initial score spread with only a +0.07 rise in error correlation across the entire rebuttal and discussion period, whereas LLM panels retain only 51\% in a single round and raise error correlation more than three times as much (+0.24; Appendix~\ref{app:interventions}). In fact, after a single discussion round, two different model families in a panel become as correlated as a single model run twice (0.72 vs.\ 0.72 across ICLR 2022, ICLR 2025, and NeurIPS 2023; Table~\ref{tab:within-vs-cross}). Nor is this collapse an artifact of eight-member panels: in a small-panel experiment across all six venues comparing random three-LLM trios against the exact same trios inside the eight-model discussion, three-LLM panels converge \emph{even more}, retaining less score spread (40\% vs.\ 47\%, significantly less on five of six venues) with a larger rise in error correlation (+0.29 vs.\ +0.26; Table~\ref{tab:small-panel}). Across venues, discussion never improves score correlation, degrades it significantly on NeurIPS 2023 and ICML 2025 (Table~\ref{tab:discussion}), and worsens systematic misjudgments on four venues: overrated papers drop less than other papers, and underrated papers drop more.

\paragraph{Review content homogenizes.} Deliberation causes individual reviews to converge textually without fixing collective blind spots. Across all six venues, an individual LLM review mentions 27--33\% of human-identified weaknesses after discussion (up from 21--27\% after a plain revision), yet the panel's collective miss rate worsens on five of six venues (with only ICLR 2021 improving slightly, from 48\% to 47\%; Table~\ref{tab:coverage-discussion}).

\begin{table}[t]
\centering\small
\setlength{\tabcolsep}{1.8pt}
\resizebox{\columnwidth}{!}{%
\begin{tabular}{@{}lccccc@{}}
\toprule
 & \textbf{Changed} & \textbf{SD} & \textbf{$\Delta$ error} & \textbf{$\Delta$ score} & \textbf{Misjudg.} \\
\textbf{Venue} & \textbf{(\%)} & \textbf{ratio} & \textbf{corr.} & \textbf{corr.} & \textbf{growth} \\
\midrule
\multicolumn{6}{@{}l}{\emph{Before ChatGPT}} \\
ICLR 2021 & 40 (3) & 0.52 & +0.23$^{*}$ & $-0.01$ & +0.08$^{*}$ \\
ICLR 2022 & 32 (4) & 0.54 & +0.25$^{*}$ & $-0.03$ & +0.02 \\
NeurIPS 2022 & 42 (3) & 0.51 & +0.24$^{*}$ & $-0.02$ & +0.08$^{*}$ \\
\midrule
\multicolumn{6}{@{}l}{\emph{After ChatGPT}} \\
NeurIPS 2023 & 46 (4) & 0.49 & +0.29$^{*}$ & $-0.05^{*}$ & +0.11$^{*}$ \\
ICLR 2025 & 33 (2) & 0.50 & +0.24$^{*}$ & $-0.03$ & +0.02 \\
ICML 2025 & 35 (4) & 0.55 & +0.28$^{*}$ & $-0.08^{*}$ & +0.10$^{*}$ \\
\bottomrule
\end{tabular}}
\caption{\textbf{Discussion halves score spread and raises error correlation without improving accuracy.} Changes relative to a plain revision. \emph{Changed}: percentage of scores revised after discussion (plain revision in parentheses). \emph{SD ratio}: post-discussion score standard deviation divided by the plain-revision value. \emph{$\Delta$ corr.}: discussion minus plain revision for error correlation and score correlation with human ratings. \emph{Misjudg.\ growth}: score shift per unit of initial overrating (positive values mean overrated papers drop less and underrated papers drop more). $^{*}$Statistically significant ($p < 0.05$, paired bootstrap).}
\label{tab:discussion}
\end{table}

\subsection[Area chair: unanimous errors]{Area chair: unanimous errors and full-cycle chaining}
\label{sec:ac}

The correlated errors of the review panel propagate directly to the meta-review stage. We provided nine distinct LLM area chairs with either the original human reviews or the panel's reviews for each paper. Even when they read the human reviews, all nine chairs reach the same decision against the official outcome on 5.8\% of papers, and on 11.2\% when they read the panel's initial reviews (pooled across venues; Table~\ref{tab:ac-rates}). Crucially, 86\% of the unanimous errors with the panel's reviews are false accepts, accepting papers the venue rejected. Distinct LLM chairs also reach roughly 80\% of a single chair's rerun self-consistency on panel reviews (0.65 vs.\ 0.83 across ICLR 2022 and 2025; Table~\ref{tab:within-vs-cross}), confirming that chair agreement reflects shared bias rather than random error.

\paragraph{Chaining stages into a continuous cycle worsens unanimous errors.} Testing each stage separately could miss corrective interactions across a continuous workflow. On matched decided submissions with author responses from ICLR 2022 ($n = 128$) and ICLR 2025 ($n = 184$), we therefore evaluate both two-stage chains (passing post-rebuttal or post-discussion panel reviews to the nine chairs) and a \emph{continuous four-stage cycle} (initial review $\to$ targeted reply to each LLM's review $\to$ reviewer revision $\to$ discussion with all revised reviews and replies visible $\to$ nine area chairs; Table~\ref{tab:ac-chained}). Although showing targeted replies during discussion roughly halves the panel's convergence relative to standard discussion (error-correlation rise +0.14 vs.\ +0.27 over plain revision; Table~\ref{tab:full-cycle-panel}), discussion still increases error correlation (+0.14 over initial reviews, 0.43 to 0.57) without improving score correlation or AUROC. Downstream, unanimous area-chair errors remain far above human reviews (4.7\% on ICLR 2022, 1.6\% on ICLR 2025) across every LLM pipeline and peak in the continuous four-stage cycle at 21.1\% on ICLR 2022 and 15.8\% on ICLR 2025 (matching or exceeding post-discussion rates, while ICLR 2025 balanced accuracy drops to 0.68 vs.\ 0.72 on initial reviews). Most full-cycle unanimous errors remain false accepts (85\% and 79\%), as author replies make the converged panel more lenient rather than more accurate. LLM area chairs do not filter out the panel's shared mistakes, and chaining stages compounds them.

\section{Do the intuitive remedies help?}
\label{sec:remedies}

To prevent correlated errors, one can intervene on \emph{who} sits on the panel, \emph{what} reviewers read, \emph{how} they interact, or \emph{who} renders the final decision. We test six such remedies against matched control panels (Appendix~\ref{app:designs}) and judge each first by its scoring (panel error, decision AUROC, and score correlation with human ratings), with error correlation as a check on reviewer independence. Most remedies meet their narrow aims. Only more model families improve on the panel's independent scores, largely through stronger individual models (Tables~\ref{tab:remedies} and~\ref{tab:remedies-full}).

\begin{table*}[t]
\centering\small
\renewcommand{\arraystretch}{1.2}
\begin{tabularx}{\textwidth}{l *{3}{>{\raggedright\arraybackslash}X}}
\toprule
\textbf{Design} & \textbf{Aim} & \textbf{Aim met?} & \textbf{Panel scores better?} \\
\midrule
\rowcolor{sectiongrey}\multicolumn{4}{l}{\emph{Who sits on the panel}} \\
\design{Families} & more independent judgment & \cellcolor{worse}\textbf{No} (errors more correlated) & \cellcolor{better}\textbf{Yes}, both groups \\
\design{Roles} & find missed weaknesses & \cellcolor{partly}\textbf{Partly} (miss rate down 2--4 points, 2021--22 only) & \cellcolor{worse}\textbf{No} (score correlation falls on 2023--25) \\
\rowcolor{sectiongrey}\multicolumn{4}{l}{\emph{What reviewers read}} \\
\design{Notes} & supply missed weaknesses & \cellcolor{better}\textbf{Yes} (56--66\% written in and endorsed) & \cellcolor{partly}\textbf{Slightly}, 2021--22 \\
\rowcolor{sectiongrey}\multicolumn{4}{l}{\emph{How reviewers interact}} \\
\design{Restricted discussion} & keep judgments independent in discussion & \cellcolor{partly}\textbf{Partly} (errors still become more correlated, though less than in full discussion) & \cellcolor{worse}\textbf{No} \\
\design{No discussion} & avoid conformity & \cellcolor{better}\textbf{Yes} & \cellcolor{better}\textbf{Yes} (vs.\ discussion) \\
\rowcolor{sectiongrey}\multicolumn{4}{l}{\emph{Who decides}} \\
\design{Human-review chairs} & reduce the chairs' unanimous errors & \cellcolor{partly}\textbf{Partly} (from 11\% to 6\% of papers, but all nine still wrong together on 2--13\%) & Not applicable \\
\bottomrule
\end{tabularx}
\caption{\textbf{Most remedies partly meet their aims, but only more model families improve on the panel's independent scores.} Each design is benchmarked against its control in Table~\ref{tab:conditions}. \emph{Restricted discussion} evaluates masking peer scores (\design{Hidden scores}), masking scores and explicit verdict statements (\design{Hidden verdicts}), or instructing reviewers to stay independent (\design{Independence}). \emph{Panel scores better} judges panel error, decision AUROC, and score correlation relative to each design's comparison baseline in the two venue groups of Figure~\ref{fig:teaser} (Table~\ref{tab:remedies-full}): \textbf{Yes} if one improves in both groups and none worsens, \textbf{Slightly} if one improves in one group and none worsens, and \textbf{No} if none improves or one worsens. Green, amber, and red mark better, mixed, and no better or worse.}
\label{tab:remedies}
\end{table*}

\subsection{Who sits on the panel}
\label{sec:who}

In \design{Families}, we compare our default panel against an eight-model panel drawn from only four model families. Adding model families improves performance on both venue groups, raising score correlation by 0.04 (Table~\ref{tab:remedies-full}). The gain comes largely from stronger individual models: pairwise error correlations rise by $+0.05$ to $+0.07$, and our four strongest models alone match the score correlation of all eight (Appendix~\ref{app:interventions}).

In \design{Roles}, we assign each reviewer the full paper alongside explicit responsibility for one dimension: soundness, experiments, clarity, or novelty (two reviewers per role). On 2021--2022 venues, role specialization marginally reduces the panel's weakness miss rate by 2--4 percentage points (Appendix~\ref{app:interventions}). However, this broader textual coverage fails to improve scoring: decision AUROC remains unchanged, panel error improves only on earlier venues, and score correlation drops by $0.04$ on 2023--2025 venues (Table~\ref{tab:remedies-full}).

\subsection{What reviewers read}
\label{sec:missed}

In \design{Notes}, we provide each reviewer with three \emph{notes}, weaknesses raised by human reviewers that the entire LLM panel overlooked, and solicit a revised review. Models selectively incorporate these notes: human annotators confirm that reviewers adopt 56--66\% of valid notes into their critiques, compared to only 9--14\% when provided decoy notes from unrelated papers (Appendix~\ref{app:annotation}). Nevertheless, this textual update yields negligible scoring gains: decision AUROC increases by just $0.01$ on 2021--2022 venues and shows no significant change on 2023--2025 venues (Table~\ref{tab:remedies-full}). Score correlation remains flat (Figure~\ref{fig:shift}, Table~\ref{tab:remedies-full}). Providing notes before generating new reviews likewise produces no significant change, ruling out score anchoring.

Because random missed weaknesses include many presentation issues (Table~\ref{tab:missed-kind}), we also test a dedicated \design{AC-cited notes} arm across all six venues ($n = 802$ papers), supplying up to three weaknesses that the area chair explicitly cites as grounds for the decision (identified by two of three LLM judges, prioritizing panel-missed flaws; Table~\ref{tab:notes-ac-cited}). AC-cited notes lower scores 5--6$\times$ more than presentation-only notes ($-0.21$ vs.\ $-0.04$ points) and roughly twice as much as random missed notes ($-0.24$ vs.\ $-0.13$ on matched papers), showing that reviewers do respond to decisive flaws. Yet score correlation ($+0.006$) and error correlation ($+0.003$) remain flat because underrated papers also drop and worsen in error ($+0.15$ points). Although AC-cited notes nudge decision AUROC up slightly ($+0.016$, $p < 0.05$), a matched control (\design{Non-cited notes}, $n = 773$ papers) supplying the same number of human-raised substantive weaknesses \emph{not} cited in the meta-review (matched on note count and panel-missed share) leaves AUROC unchanged ($-0.001$, not significant, versus $+0.017$ for AC-cited over non-cited, $p < 0.05$). AC-cited notes drop rejected papers 0.07 points more than non-cited notes (vs.\ 0.03 on accepted papers), showing that the small AUROC bump reflects decision cues encoded in meta-review selection rather than improved panel discrimination (Table~\ref{tab:notes-ac-cited}).

\subsection{How reviewers interact}
\label{sec:how}

We test two ways to change how reviewers interact: restricting what they see during discussion, and skipping discussion.

\paragraph{\design{Restricted discussion}.} Deliberation propagates shared errors (Section~\ref{sec:discussion}). To test whether this conformity is driven by overt numerical and verdict anchors, we evaluate three restricted discussion formats against a plain revision: masking peer scores (\design{Hidden scores}), masking scores and explicit verdict statements such as ``leans toward acceptance'' (\design{Hidden verdicts}), and providing full reviews while explicitly instructing models to independently verify claims (\design{Independence}). These restrictions mitigate only one-third to one-half of the discussion-induced rise in error correlation. Furthermore, on 2023--2025 venues, all three restricted formats degrade scoring accuracy to the same extent as full discussion (Table~\ref{tab:remedies-full}). This shows that models conform even without explicit scores or verdicts.

\paragraph{\design{No discussion}.} The only effective interaction strategy is to bypass discussion entirely, retaining the panel's initial independent scores. Skipping deliberation averts the performance drop of full discussion (Table~\ref{tab:remedies-full}).

\subsection{Who decides}
\label{sec:decides}

When the nine LLM area chairs evaluate human-written reviews rather than panel reviews (\design{Human-review chairs}), unanimous error rates fall from 11\% to 6\% pooled across venues (Table~\ref{tab:ac-rates}). Crucially, because the official conference decisions were made from those human reviews, this alignment advantage makes the human-review condition a \emph{favorable upper bound} for LLM area chairs, meaning the unanimous error rate on human reviews is a \emph{conservative floor}. Even when reading the exact human reviews behind the official decision, all nine chairs still unanimously reach the wrong outcome on 2--13\% of submissions (matching panel-induced error rates on NeurIPS 2022 and ICML 2025), and distinct chairs share 55--73\% of their rerun self-consistency (Table~\ref{tab:within-vs-cross}). Correlated decision errors therefore persist at the meta-review stage even when the input reviews are independent and human-written.

\section{Why the remedies fail}
\label{sec:mechanism}

\begin{figure*}[!t]
\centering
\includegraphics[width=0.95\textwidth]{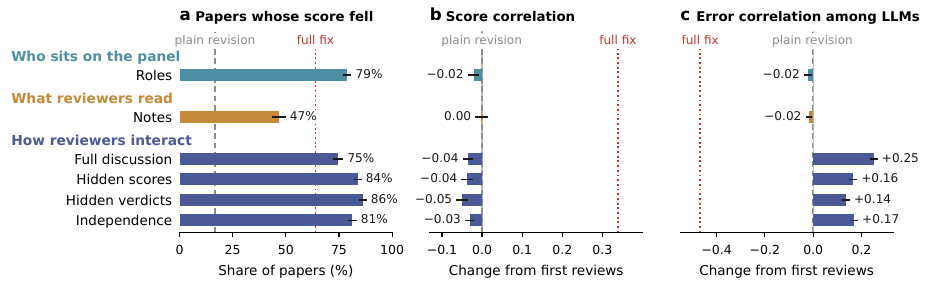}
\caption[Remedies induce collective score shifts rather than targeted corrections]{\textbf{Remedies induce collective score shifts rather than correcting misjudged papers.} Changes relative to initial independent reviews pooled across all six venues (error bars denote 95\% bootstrap intervals). (a)~Proportion of papers whose mean panel score decreased. (b)~Change in score correlation with human ratings. (c)~Change in pairwise error correlation among panel members. Dashed lines denote the plain revision. Dotted lines indicate the idealized \emph{full fix} (Appendix~\ref{app:setup}), which lowers only the 64\% of overrated submissions, elevates score correlation to 1.0, and removes shared error. Interventions that do not modify review scores are omitted.}
\label{fig:shift}
\end{figure*}

To see why these remedies fail, we compare their score changes with a \emph{full fix} that sets each paper's panel score to its mean human rating (Figure~\ref{fig:shift}).

\paragraph{Interventions change review content without improving discrimination.} While \design{Notes}, \design{Roles}, and discussion all enrich written critiques (Sections~\ref{sec:discussion} and~\ref{sec:remedies}), numerical discrimination remains decoupled from textual coverage. Nor are missed substantive flaws ignored: three substantive notes lower scores similarly whether the panel missed them or had already raised them ($-0.22$ vs.\ $-0.26$ points; Appendix~\ref{app:interventions}). Yet none of these interventions improves score correlation, while discussion formats actively degrade it (Figure~\ref{fig:shift}b). Both supplying area-chair-cited or matched non-cited substantive flaws (Section~\ref{sec:missed}) and scoring complete human reviews (Section~\ref{sec:independent}) confirm this disconnect: added evidence shifts scores non-selectively without improving discrimination.\footnote{Running the panel on an earlier draft of this paper produces the same convergence pattern (Appendix~\ref{app:self}).}

\paragraph{Scores shift down together across overrated and underrated papers alike.} Paper-level diagnostics and rank correlations confirm indiscriminate downward score shifts rather than targeted error correction (Table~\ref{tab:remedy-direction}). Every intervention except \design{Notes} reduces scores across 75--86\% of papers, far exceeding the 64\% of submissions the panel originally overrated (Figure~\ref{fig:shift}a). Splitting submissions by initial error direction shows that every remedy lowers initially underrated papers nearly as much as, or more than, initially overrated ones: 70\% of underrated papers under \design{Roles} and 84--89\% under all four discussion formats move downward (away from humans), versus only 3--7\% moving upward under discussion. Consequently, absolute-error gains on overrated papers are offset under \design{Notes}, exceeded under \design{Roles}, and roughly doubled as error increases on underrated papers across all four discussion variants (and similarly under \design{AC-cited} and \design{Non-cited notes}, where underrated error grows by $+0.15$ and $+0.13$ points; Table~\ref{tab:notes-ac-cited}). Rank correlations mirror Pearson correlation (Figure~\ref{fig:shift}b): Spearman's $\rho$ and Kendall's $\tau_b$ show no ranking improvement under any remedy and degrade under every discussion format (Table~\ref{tab:remedy-direction}). During discussion, conformity compounds this downward shift (Table~\ref{tab:discussion}).

Because the members move together, their shared errors persist across all tested interventions. Pairwise error correlation barely budges under \design{Roles} or \design{Notes}, and sharply increases by $+0.14$ to $+0.25$ during discussion (Figure~\ref{fig:shift}c) and by $+0.05$ to $+0.07$ under multi-family expansion (Table~\ref{tab:remedies-full}), the opposite of the full fix. In Section~\ref{sec:guidelines}, we translate these mechanistic findings into actionable guidelines for designing LLM review panels that maintain genuine reviewer independence.

\section[Design guidelines for LLM review panels]{Design guidelines for LLM review panels}
\label{sec:guidelines}

Our empirical findings motivate four practical guidelines for integrating LLMs into scientific peer review.

\paragraph{G1. Benchmark multi-agent deliberation against independent score averaging.} None of the discussion settings we tested improved scoring accuracy, rankings, or collective blind spots, including standard discussion, three-LLM panels, discussion with targeted author replies in a continuous four-stage cycle (Sections~\ref{sec:discussion} and~\ref{sec:ac}), and restricted discussion hiding peer scores or verdicts (Section~\ref{sec:how}). Instead, every protocol increased error correlation. Because models conform through semantic arguments even when scores and verdicts are masked, deliberative protocols should only be adopted if they demonstrably outperform a simple average of pre-discussion independent scores.

\paragraph{G2. Prioritize individual model capability over model-family diversity.} Expanding a panel across more model families improved performance largely because the added models were individually stronger. In fact, error correlations increased (Table~\ref{tab:remedies-full}), and at equal panel size stronger models alone produce this pattern (Appendix~\ref{app:interventions}). Sourcing models across distinct families or providers does not guarantee evaluative independence.

\paragraph{G3. Use specialized roles to expand qualitative coverage.} Prompting reviewers with specialized focus areas reduces weakness miss rates (Section~\ref{sec:who}), and feeding back overlooked or area-chair-cited flaws successfully encourages models to incorporate them into their written critiques (Section~\ref{sec:missed}). However, richer textual coverage shifts scores non-selectively without improving score correlation or rankings (Section~\ref{sec:mechanism}). Specialized roles and feedback should be deployed to surface overlooked points for human inspection.

\paragraph{G4. Use LLMs to assist human reviewers and chairs.} Because shared panel errors scale poorly across models and compound through chained area-chair decisions (Sections~\ref{sec:independent} and~\ref{sec:ac}), LLMs should support human reviewers and chairs as assistive tools, for example by flagging potential weaknesses for human verification, while final scoring and decisions stay in human hands. When a borderline submission requires additional independent judgment, venues should recruit an extra human reviewer (Table~\ref{tab:scaling}).

\section{Conclusion}
\label{sec:conclusion}

A panel of LLM reviewers takes the form of a committee while retaining shared blind spots and scoring errors. Across six venues, panel members miss the same substantive and area-chair-repeated weaknesses and misjudge the same papers, and these shared errors persist through rebuttal, discussion, and the area chair's decision, both in isolated stages and across a continuous four-stage cycle. The tested remedies lower scores indiscriminately rather than making targeted corrections and leave shared scoring errors in place, while the gain from adding model families comes largely from stronger individual models. We caution against autonomous end-to-end LLM review. Until panels achieve genuinely independent judgment across the full workflow, LLMs should remain assistive tools while scoring and acceptance decisions stay with humans.

\section*{Limitations}

Peer review has no ground truth, so we evaluate panels against the recorded human process, itself an imperfect reference whose official ratings reflect post-discussion scores (pre-discussion snapshots exist for two venues, Appendix~\ref{sec:robustness}). Our LLM discussion runs as one synchronous round rather than multi-round asynchronous human deliberation. Reviews and decisions from earlier venues are likely in the models' training data, which flatters panel accuracy on those venues (Appendix~\ref{sec:robustness}). Finally, our reviewers read only the paper text. Tool-assisted reviewers that run code, search the literature, or verify claims may err differently, and building panels with independent errors remains open.

\section*{Ethical considerations}

The released data contain LLM-generated reviews and area-chair decisions for real submissions, including rejected and withdrawn ones. We omit complete paper texts and human review documents. The release includes attributed review excerpts, extracted points, and public OpenReview identifiers, decisions, and ratings.

\bibliography{references}

\appendix
\newpage
\clearpage

\appendix

\section{Extended related work}
\label{app:related}

\paragraph{LLM judges and juries.} LLM-as-judge studies \citep{li2025judge} document position and self-preference biases \citep{zheng2023judging,panickssery2024llm} and leniency, with high agreement that can hide large differences in scores \citep{thakur2025judging}. Juries of several models are proposed to reduce any one judge's bias \citep{verga2024replacing}, but panels of judges yield fewer independent votes than their size suggests \citep{kohli2026nine,li2026judges}. Sharing one model across decisions can concentrate errors on the same people  \citep{bommasani2022picking}, and LLMs make correlated errors on labeled tasks \citep{kim2025correlated}. These studies use tasks with known answers. We study a task without one, against the human committee that reviewed the same papers.

\paragraph{Homogeneity of model outputs.} Different models write similar open-ended text \citep{jiang2025hivemind}, narrow the range of opinions in their training data \citep{wu2025monoculture}, and make a narrower range of claims than a search baseline \citep{wright2025knowledge}. Asking a model for a distribution over answers recovers some of the lost variety \citep{zhang2025verbalized}.  LLM reviewers also write unusually homogeneous reviews across papers \citep{baumann2026stop}, and a theoretical analysis argues that giving every reviewer the same AI assessment creates shared blind spots \citep{gans2026designing}. These measures describe what models write. We ask whether models misjudge the same papers, and separate shared blind spots from shared mistakes. We also find that more model families make the errors more correlated, not less.

\paragraph{LLM reviewers.}  Most studies evaluate one model's reviews against human reviews, finding higher and less varied scores, generic criticism, and missed weaknesses \citep{liang2024can,zurawicki2026praib,li2026reviewer,fichtl2026aiassisted}, or build agents that review papers end to end \citep{lu2024aiscientist,darcy2024marg}. Focus-level evaluations show where LLM reviews miss what humans attend to \citep{shin2025blind}, early work explored LLMs as paper reviewers \citep{liu2023reviewergpt}, and benchmarks score LLM reviewers against human reviews across venues \citep{loc2026prism,p2026reviewarena}. Reviews written with LLM help are already common at ML venues \citep{liang2024monitoring}, which is one reason we include venues reviewed before the prevalent use of LLMs. Fully LLM-written reviews compress ratings and separate papers poorly by quality, and the apparent preference of LLM-assisted reviews for LLM-assisted papers disappears once paper quality is controlled for \citep{sharma2026favor}. LLM reviewers also favor authors from highly ranked institutions \citep{vasu2025justice}. Closest to our notes experiment, \citet{scoreanchors2026} show that giving an LLM reviewer a reference score changes the reasons it writes. We test the reverse: whether giving it evidence changes its score.  Unlike these studies, we evaluate a panel against the human process on the same papers, stage by stage.

\paragraph{Multi-agent deliberation.}  Simulated reviewers converge after discussion \citep{jin2024agentreview}, and debate among LLMs often does no better than majority voting \citep{choi2025debate}. Not every change of position in a multi-agent debate is conformity \citep{hao2026flips}, and taxonomies of multi-agent failures catalogue how agent teams break down \citep{cemri2025mast}. We intervene on the discussion itself, removing peers' scores and verdicts, compare it with a plain revision without peers, and find that reviewers converge through each other's arguments, not only their scores or verdicts, without improving the panel's scores.

\paragraph{Rebuttals and deliberation among humans.} Human reviewers change their scores little after rebuttals \citep{gao2019rebuttal}, and social influence can undermine the wisdom of crowds \citep{lorenz2011social}. We compare LLM panels with the human process on the same papers at both stages.

\paragraph{Comparison with the closest multi-reviewer studies.} Three prior or contemporaneous studies share elements of our setting; we explicitly distinguish what our study validates from what is new:
\begin{itemize}[leftmargin=*,itemsep=1pt,topsep=2pt]
\item \emph{\citet{jin2024agentreview}:} \textbf{Validated:} LLM reviewers converge in score during discussion. \textbf{New:} Beyond single-model personas evaluated without human committees or re-prompting controls, we evaluate eight distinct model families against real human committees and plain-revision controls, showing that conformity inflates cross-model error correlation up to single-model rerun consistency without improving accuracy, even when peer scores and verdicts are masked.
\item \emph{\citet{douven2026refereeing}:} \textbf{Validated:} Heterogeneous LLM panels align moderately with official conference accept/reject decisions. \textbf{New:} Beyond binary accept/reject alignment (primarily via comparative batch ranking) without held-out human rating baselines or author rebuttals, we audit all four single-paper review stages, quantify cross-family scoring-error correlation (2--4$\times$ human, robust to reference-noise correction), and diagnose why six intuitive remedies fail.
\item \emph{\citet{kim2026limits}:} \textbf{Validated:} Initial LLM reviews overlap only partially with human criticisms and overlap more heavily with each other than human reviewers do. \textbf{New:} Beyond initial-review textual overlap, we show that shared blind spots extend to correlated scoring errors (persisting even when models score complete human reviews), discussion conformity, and unanimous area-chair errors, while feeding back missed or area-chair-cited weaknesses improves textual coverage without fixing scoring accuracy or paper rankings.
\end{itemize}

\FloatBarrier
\section{Setup details}
\label{app:setup}

\paragraph{Venues and sample composition.} Table~\ref{tab:venues} summarizes the evaluated venues and sample distributions. Each experiment includes all submissions satisfying the relevant stage criteria for which all eight LLM reviews were successfully parsed. Specifically, the \design{Notes} experiment requires submissions with at least three human-identified weaknesses missed by the entire panel and at least three identified by at least one model; the rebuttal evaluation requires an author response; and the area chair evaluation requires an official accept/reject outcome. Withdrawn submissions are included in weakness-coverage and correlation analyses, but excluded from decision AUROC and area chair evaluations. NeurIPS publicly archives rejected submissions only when authors explicitly opt in.

\begin{table}[!htb]
\centering\small
\setlength{\tabcolsep}{4pt}
\begin{tabular}{@{}lrrrrl@{}}
\toprule
\textbf{Venue} & \textbf{Papers} & \textbf{Acc.} & \textbf{Rej.} & \textbf{Wdr.} & \textbf{Scale} \\
\midrule
\multicolumn{6}{@{}l}{\emph{Before ChatGPT}} \\
ICLR 2021 & 296 & 100 & 100 & 96 & 1--10 \\
ICLR 2022 & 225 & 66 & 79 & 80 & ICLR \\
NeurIPS 2022 & 183 & 100 & 83 & -- & 1--10 \\
\midrule
\multicolumn{6}{@{}l}{\emph{After ChatGPT}} \\
NeurIPS 2023 & 200 & 100 & 100 & -- & 1--10 \\
ICLR 2025 & 300 & 100 & 100 & 100 & ICLR \\
ICML 2025 & 200 & 100 & 100 & -- & 1--5 \\
\bottomrule
\end{tabular}
\caption{\textbf{Overview of evaluated venues and paper samples.} \emph{Acc.}, \emph{Rej.}, and \emph{Wdr.} denote accepted, rejected, and withdrawn papers, respectively. \emph{Scale}: the venue's rating scale. The discrete 6-point ICLR scale corresponds to ratings $\{1, 3, 5, 6, 8, 10\}$.}
\label{tab:venues}
\end{table}

\paragraph{Experimental conditions.} Table~\ref{tab:conditions} details each experimental condition, specifying reviewer inputs, generation format (revision or new review), and comparison baselines.

\begin{table*}[!t]
\centering\small
\renewcommand{\arraystretch}{1.15}
\begin{tabularx}{\textwidth}{@{}l X l p{3.2cm}@{}}
\toprule
\textbf{Condition} & \textbf{Inputs provided to reviewer} & \textbf{Output} & \textbf{Comparison baseline} \\
\midrule
\multicolumn{4}{@{}l}{\emph{Review stages}} \\
Independent review & Paper text & Initial review & -- \\
Plain revision & Paper text and model's own initial review & Revision & -- \\
Rebuttal & Plain revision + author rebuttal (human reviews excluded) & Revision & Plain revision \\
Reply to own review & Plain revision + reply to the model's own review, written by GPT-5.1 as the authors from the paper and the author rebuttal (ICLR 2022, ICLR 2025) & Revision & Plain revision \\
Discussion & Plain revision + peer initial reviews and scores (anonymized, 1 round) & Revision & Plain revision \\
Discussion with replies & Post-reply revision + all peers' post-reply reviews and targeted replies (anonymized, 1 round; ICLR 2022, ICLR 2025) & Revision & Plain revision / Discussion \\
Small-panel discussion & Plain revision + 2 peer initial reviews and scores from a seeded random 3-LLM trio (all 6 venues) & Revision & Same trio in 8-LLM discussion \\
Area chair & Paper text and panel's eight initial reviews (also chained post-rebuttal, post-discussion, and full-cycle reviews on ICLR 2022, ICLR 2025) & Decision & Human-review chairs \\
\midrule
\multicolumn{4}{@{}l}{\emph{Who sits on the panel}} \\
Families & Paper text & Initial review & Four-family panel \\
Roles & Paper text + designated focus dimension (soundness, experiments, clarity, novelty; 2 reviewers per role) & Initial review & Independent review \\
\addlinespace
\multicolumn{4}{@{}l}{\emph{What reviewers read}} \\
Notes & Plain revision + 3 human-identified weaknesses missed by the panel (framed as notes from an external reader) & Revision & Plain revision \\
Notes, fresh review & Paper text + identical 3 missed notes & Initial review & Fresh review without notes \\
Already-raised notes & Plain revision + 3 weaknesses already identified by some panel reviewer & Revision & Plain revision \\
Other-paper notes & Plain revision + 3 decoy weaknesses from an unrelated paper & Revision & Plain revision \\
AC-cited notes & Plain revision + up to 3 weaknesses cited in the official meta-review (2-of-3 LLM judges, panel-missed first; all 6 venues, $n = 802$) & Revision & Plain revision \\
Non-cited notes & Plain revision + count- and missed-rate-matched substantive human weaknesses not cited by the AC (all 6 venues, $n = 773$) & Revision & Plain revision / AC-cited notes \\
\addlinespace
\multicolumn{4}{@{}l}{\emph{How reviewers interact}} \\
Hidden scores & Discussion format with peer scores masked & Revision & Plain revision \\
Hidden verdicts & Hidden scores with explicit verdict phrases masked via keyword matching & Revision & Plain revision \\
Independence & Discussion format + prompt instructing model to verify peer claims against the paper rather than follow peer scores & Revision & Plain revision \\
No discussion & Retains initial independent scores (no interaction) & -- & Discussion \\
\addlinespace
\multicolumn{4}{@{}l}{\emph{Who decides}} \\
Human-review chairs & Paper text and official final human reviews with scores & Decision & Area chair \\
\bottomrule
\end{tabularx}
\caption{\textbf{Comprehensive overview of experimental conditions.} ``Plain revision +'' denotes providing the paper, the model's own initial review, and the specified intervention. All single-stage revisions originate from identical initial reviews; the continuous four-stage cycle feeds each stage's outputs sequentially into the next. Accept/reject decisions are benchmarked against official conference outcomes. Model inferences use temperature 1.0 with paper titles omitted to prevent retrieval bias.}
\label{tab:conditions}
\end{table*}

\paragraph{Reviews, weaknesses, and LLM judge.} Each model generates one review per submission at temperature 1.0, structured into summary, strengths, weaknesses, questions, and a numerical score on the venue's native scale. Paper text is extracted from submitted PDFs with titles stripped. Prompts explicitly instruct models to ignore formatting and PDF extraction artifacts. To extract reference weaknesses, GPT-5.6 Luna identifies distinct flaws raised in human reviews, records reviewer attribution, and categorizes each flaw (e.g., methodological soundness, empirical validity, clarity). Gemini 3.5 Flash Lite serves as an automated judge, evaluating whether a given review identifies each human-flagged flaw as \emph{specifically raised}, \emph{partially raised}, or \emph{absent}. Weaknesses marked as specific or partial are both counted as identified. Appendix~\ref{app:prompts} shows the prompts, and the full prompts are released with the code.

\paragraph{Miss rate by number of reviews.} Table~\ref{tab:missrate} gives the values behind Figure~\ref{fig:evidence}.

\begin{table}[t]
\centering\small
\setlength{\tabcolsep}{3.2pt}
\begin{tabular}{@{}lcccccccc@{}}
\toprule
 & \multicolumn{8}{c}{\textbf{Reviews pooled}} \\
\cmidrule(lr){2-9}
\textbf{Venue} & \textbf{1} & \textbf{2} & \textbf{3} & \textbf{4} & \textbf{5} & \textbf{6} & \textbf{7} & \textbf{8} \\
\midrule
\multicolumn{9}{@{}l}{\emph{Before ChatGPT}} \\
ICLR 2021 & 79 & 69 & 62 & 58 & 54 & 52 & 49 & 47 \\
ICLR 2022 & 79 & 68 & 62 & 57 & 53 & 51 & 48 & 46 \\
NeurIPS 2022 & 77 & 67 & 60 & 56 & 52 & 49 & 47 & 45 \\
\midrule
\multicolumn{9}{@{}l}{\emph{After ChatGPT}} \\
NeurIPS 2023 & 76 & 64 & 57 & 52 & 49 & 46 & 43 & 41 \\
ICLR 2025 & 76 & 64 & 56 & 51 & 47 & 43 & 41 & 38 \\
ICML 2025 & 72 & 59 & 51 & 45 & 41 & 38 & 35 & 33 \\
\midrule
Human reviewers & 65 & 39 & 18 & 0 & -- & -- & -- & -- \\
\bottomrule
\end{tabular}
\caption{\textbf{Eight pooled LLM reviews still miss 33--47\% of human-raised weaknesses.} Percentage of a paper's human-raised weaknesses that no pooled review mentions (Figure~\ref{fig:evidence}). Venue rows pool reviews from the eight-family panel, one per model. The human row pools the paper's own human reviews, averaged over venues, and reaches 0\% at four reviewers by construction.}
\label{tab:missrate}
\end{table}

\paragraph{Missed weaknesses by kind and AC-repeated weaknesses.} Table~\ref{tab:missed-kind} splits the weaknesses the panel misses by the kind the extraction records. The panel misses presentation issues far more often than substantive ones, yet substantive weaknesses still make up about half of all misses, and weaknesses about soundness or experiments 27--40\%. To test whether shared blind spots extend to the specific flaws driving acceptance decisions, we also used three LLM judges (two-of-three majority rule) to identify human-raised weaknesses directly repeated by the official area chair in the meta-review across all six venues. Even on these decisive AC-repeated weaknesses, eight pooled LLM reviews still miss 19\% (vs.\ 47\% of non-AC-repeated weaknesses), and a single LLM misses 60\% (vs.\ 80\%).

\begin{table}[!htb]
\centering\small
\setlength{\tabcolsep}{2.4pt}
\begin{tabular}{@{}lrcccc@{}}
\toprule
 & & \multicolumn{2}{c}{\textbf{Missed (\%)}} & \multicolumn{2}{c}{\textbf{Share of misses (\%)}} \\
\cmidrule(lr){3-4}\cmidrule(lr){5-6}
\textbf{Venue} & \textbf{Weak.} & \textbf{Subst.} & \textbf{Pres.} & \textbf{Subst.} & \textbf{Rigor} \\
\midrule
\multicolumn{6}{@{}l}{\emph{Before ChatGPT}} \\
ICLR 2021 & 6{,}093 & 33 & 77 & 48 & 33 \\
ICLR 2022 & 4{,}543 & 33 & 74 & 49 & 35 \\
NeurIPS 2022 & 3{,}160 & 29 & 77 & 43 & 27 \\
\midrule
\multicolumn{6}{@{}l}{\emph{After ChatGPT}} \\
NeurIPS 2023 & 2{,}917 & 31 & 68 & 54 & 36 \\
ICLR 2025 & 4{,}714 & 28 & 68 & 55 & 39 \\
ICML 2025 & 1{,}436 & 25 & 60 & 56 & 40 \\
\bottomrule
\end{tabular}
\caption{\textbf{The panel misses presentation issues most often, but about half of its misses are substantive.} Human-raised weaknesses that none of the eight first reviews raises, split by the kind the extraction records: substantive (about the work) or presentation (about how it is written or shown). Rigor: substantive weaknesses about soundness or experiments. Weak.: number of human-raised weaknesses. Across all six venues, eight pooled LLMs also miss 19\% of weaknesses directly repeated by the official area chair (vs.\ 47\% of other flaws; single LLM: 60\% vs.\ 80\%).}
\label{tab:missed-kind}
\end{table}

\paragraph{Evaluation metrics.} Scores are normalized to $[0, 1]$ per venue, with absolute score differences reported on a 1--10 scale ($[0, 1]$ differences multiplied by 9).
\begin{itemize}[leftmargin=*,itemsep=1pt,topsep=2pt]
\item \emph{Error correlation:} To isolate paper-level misjudgments from individual reviewer calibration, we fit an ordinary least squares regression for each model $m$:
\begin{equation}
s_{mp} = a_m + b_m \bar{h}_p + e_{mp},
\end{equation}
where $s_{mp}$ is the model's score for paper $p$, $\bar{h}_p$ is the mean human rating, and $e_{mp}$ represents the residual error. Model-specific parameters ($a_m, b_m$) absorb baseline differences in leniency and scale dispersion. We compute the Pearson correlation of residual vectors $e_{mp}$ between each model pair and report the pairwise mean across all pairs.
\item \emph{Committee scaling:} On papers with $\ge 4$ human ratings, we hold out one human reviewer, compute the Pearson correlation between a committee's mean score and that held-out rating, and average over all model panel subsets and 200 random draws of held-out reviewers and human committees. Because OpenReview scores reflect final post-rebuttal/discussion consensus, this benchmarks panels against the completed human process.
\item \emph{Full fix benchmark:} An idealized reference (Figure~\ref{fig:shift}) that maps each submission's panel score directly to its mean human rating $\bar{h}_p$. This lowers scores for exactly the 64\% of submissions the panel originally overrated, elevates score correlation to 1.0, and leaves no shared error, which panel (c) marks as an error correlation of 0. Its dotted lines in Figure~\ref{fig:shift} are (a) the share of papers whose first-review panel mean lies above the mean human rating, pooled over the six venues, (b) one minus the first-review score correlation, and (c) minus the first-review error correlation, both averaged over the venues. The dashed lines give the same three measures for the plain revision.
\end{itemize}
Statistical significance ($p < 0.05$) and figure error bands are computed via paper-level bootstrap resampling (paired when evaluating differences between conditions).

\section{Robustness}
\label{sec:robustness}

\paragraph{Per-venue committee performance.} Table~\ref{tab:levels} gives the correlations behind Table~\ref{tab:scaling} (venue rows) and Figure~\ref{fig:teaser} (pooled rows). Table~\ref{tab:leaderboard} breaks the one-LLM column down by model: Kimi K3 agrees most closely with human ratings on average, and on every venue it agrees more closely than a single human reviewer.

\begin{table}[!htb]
\centering\small
\setlength{\tabcolsep}{4pt}
\begin{tabular}{@{}lrccccc@{}}
\toprule
 & & \multicolumn{2}{c}{\textbf{LLMs}} & \multicolumn{3}{c}{\textbf{Humans}} \\
\cmidrule(lr){3-4}\cmidrule(lr){5-7}
\textbf{Venue} & \textbf{Papers} & \textbf{1} & \textbf{8} & \textbf{1} & \textbf{2} & \textbf{3} \\
\midrule
\multicolumn{7}{@{}l}{\emph{Before ChatGPT}} \\
ICLR 2021 & 295 & 0.50 & 0.57 & 0.42 & 0.50 & 0.54 \\
ICLR 2022 & 225 & 0.43 & 0.53 & 0.44 & 0.52 & 0.55 \\
NeurIPS 2022 & 181 & 0.33 & 0.40 & 0.25 & 0.33 & 0.36 \\
\midrule
\multicolumn{7}{@{}l}{\emph{After ChatGPT}} \\
NeurIPS 2023 & 193 & 0.34 & 0.42 & 0.23 & 0.30 & 0.33 \\
ICLR 2025 & 260 & 0.33 & 0.43 & 0.40 & 0.48 & 0.52 \\
ICML 2025 & 141 & 0.28 & 0.39 & 0.22 & 0.29 & 0.32 \\
\midrule
2021--22 pooled & 701 & 0.43 & 0.51 & 0.40 & 0.47 & 0.52 \\
2023--25 pooled & 594 & 0.30 & 0.40 & 0.31 & 0.38 & 0.42 \\
\bottomrule
\end{tabular}
\caption{\textbf{Committee score correlation with held-out human ratings across venues.} Pearson correlation between committee mean scores and held-out human ratings across varying committee sizes (evaluated on papers with $\ge 4$ human ratings). Venue rows compute the correlation within each venue. Pooled rows compute one correlation over all papers of the group, as in Figure~\ref{fig:teaser}.}
\label{tab:levels}
\end{table}

\begin{table*}[!t]
\centering\small
\setlength{\tabcolsep}{6pt}
\begin{tabular}{@{}lccccccc@{}}
\toprule
 & \multicolumn{3}{c}{\emph{Before ChatGPT}} & \multicolumn{3}{c}{\emph{After ChatGPT}} & \\
\cmidrule(lr){2-4}\cmidrule(lr){5-7}
 & \textbf{ICLR} & \textbf{ICLR} & \textbf{NeurIPS} & \textbf{NeurIPS} & \textbf{ICLR} & \textbf{ICML} & \\
\textbf{Reviewer} & \textbf{2021} & \textbf{2022} & \textbf{2022} & \textbf{2023} & \textbf{2025} & \textbf{2025} & \textbf{Mean} \\
\midrule
Kimi K3 & 0.53 & 0.49 & 0.42 & 0.42 & 0.43 & 0.33 & 0.44 \\
Qwen3.8 & 0.55 & 0.49 & 0.38 & 0.38 & 0.41 & 0.32 & 0.42 \\
Claude Sonnet 5 & 0.55 & 0.46 & 0.35 & 0.37 & 0.32 & 0.33 & 0.40 \\
Grok 4.7 & 0.55 & 0.47 & 0.35 & 0.35 & 0.35 & 0.25 & 0.39 \\
Gemini 3.1 Pro & 0.50 & 0.45 & 0.35 & 0.38 & 0.35 & 0.28 & 0.39 \\
GLM-5.2 & 0.46 & 0.42 & 0.35 & 0.31 & 0.31 & 0.22 & 0.34 \\
GPT-5.6 Terra & 0.49 & 0.42 & 0.30 & 0.28 & 0.27 & 0.21 & 0.33 \\
DeepSeek V4 Flash & 0.36 & 0.23 & 0.18 & 0.21 & 0.21 & 0.26 & 0.24 \\
\midrule
One human reviewer & 0.42 & 0.44 & 0.25 & 0.23 & 0.40 & 0.22 & 0.33 \\
\bottomrule
\end{tabular}
\caption{\textbf{Kimi K3 is the strongest single reviewer on average.} Pearson correlation between each model's first-review score and a held-out human rating, computed as the one-LLM column of Table~\ref{tab:levels}, whose value is the mean over the eight models. \emph{One human reviewer} is the one-human column. Models are ordered by their mean over the six venues.}
\label{tab:leaderboard}
\end{table*}

\paragraph{Independent references for error correlation.} Because model errors are computed relative to the mean human rating, common reference noise could artificially inflate pairwise error correlations. As a check, for each model pair on each submission, we compute errors against two distinct, randomly drawn human reviewers (averaged over 50 resamplings). Error correlation stays at 0.31--0.52, close to the 0.30--0.57 of the standard full-human-mean residual measure on every venue (which differs slightly from the 0.36--0.62 leave-two-out reference measure used for human-vs.-LLM comparison in Appendix~\ref{app:humanbaseline}). Furthermore, replacing the linear calibration fit with a quadratic polynomial leaves error correlations unchanged across all venues.

\paragraph{{Pre-discussion human ratings.}} Final OpenReview ratings are set after rebuttal and discussion, so the human reviewers of a paper may not be independent of one another. ICLR posts reviews during the review period, and two public snapshots taken the day after reviews were released record the initial ratings: a crawl of ICLR 2021 on 11 November 2020\footnote{\url{https://github.com/evanzd/ICLR2021-OpenReviewData}, file \texttt{ratings.20201111.tsv}.} and the Paper Copilot archive of ICLR 2025 on 13 November 2024 \citep{yang2026papercopilot}. These snapshots are not official records and may contain errors or biases. They do not identify reviewers, so we keep the papers whose snapshot has as many ratings as the final record (287 and 258 papers). Before discussion, human reviewers agree much less with each other, and every correlation drops (Table~\ref{tab:prediscussion}). Adding seven LLMs still gains less than adding two humans (55\% and 78\% of the human gain, both significant). At full size, the eight-LLM panel matches three pre-discussion humans on ICLR 2025 (difference $+0.02$, not significant) and exceeds them on ICLR 2021 ($+0.13$, $p < 0.05$). Human error correlation also falls before discussion, from 0.23 to 0.16 on ICLR 2021 and from 0.21 to 0.14 on ICLR 2025, while LLM error correlation stays at 0.65 and 0.50, so the gap in Table~\ref{tab:humanbaseline} widens.

\begin{table}[!htb]
\centering\small
\setlength{\tabcolsep}{3.5pt}
\begin{tabular}{@{}llccccc@{}}
\toprule
 & & \multicolumn{2}{c}{\textbf{LLMs}} & \multicolumn{2}{c}{\textbf{Humans}} & \textbf{Gain} \\
\cmidrule(lr){3-4}\cmidrule(lr){5-6}
\textbf{Venue} & \textbf{Ratings} & \textbf{1} & \textbf{8} & \textbf{1} & \textbf{3} & \textbf{ratio} \\
\midrule
ICLR 2021 & Final & 0.49 & 0.56 & 0.41 & 0.53 & 59\%$^{*}$ \\
 & Initial & 0.42 & 0.47 & 0.24 & 0.35 & 55\%$^{*}$ \\
ICLR 2025 & Final & 0.34 & 0.43 & 0.41 & 0.52 & 85\% \\
 & Initial & 0.27 & 0.34 & 0.23 & 0.33 & 78\%$^{*}$ \\
\bottomrule
\end{tabular}
\caption{{\textbf{Adding LLMs gains less than adding humans, before and after reviewer discussion.} Correlation of committee mean scores with a held-out human rating, using the final or the initial (pre-discussion) human ratings, on the same papers and LLM reviews. \emph{Gain ratio}: the gain from one to eight LLMs as a percentage of the gain from one to three humans, computed from unrounded correlations. $^{*}$Statistically significant ($p < 0.05$, paired bootstrap). Initial ratings come from unofficial snapshots (see text).}}
\label{tab:prediscussion}
\end{table}

\paragraph{Shared evidence.} To test whether correlated errors come only from the weaknesses each model misses in its own review, we evaluated an experiment with the four-family panel on 2023--2025 venues where models scored papers based on human-written reviews rather than writing their own reviews. Error correlation remained nearly as high as when models scored their own reviews (0.53 vs.\ 0.57). This confirms that shared textual omissions do not account for shared scoring errors.

\paragraph{Alternative reference sets for weakness coverage.} In Figure~\ref{fig:evidence}, evaluating coverage against a paper's own human reviews mechanically favors human committees as committee size approaches the full reviewer count. We evaluate two alternative reference sets on ICLR 2022 to address this:
\begin{itemize}[leftmargin=*,itemsep=1pt,topsep=2pt]
\item \emph{Held-out human reviewer:} Benchmarked against a single held-out human reviewer, human committees miss 82\%, 70\%, and 62\% of weaknesses at sizes 1--3, while LLM committees miss 76\%, 65\%, and 59\%. Although individual LLM reviews match humans one-for-one, scaling to 24 LLM reviews (three runs across eight models) plateaus at a 31\% miss rate.
\item \emph{Union of human and model-unique weaknesses:} Evaluating against the combined union of human-raised and model-unique flaws, 24 LLM reviews miss 26--34\% (depending on panel roster), whereas four humans miss 54\%. (Note that LLM-exclusive points in this union were identified automatically and not checked for factual validity.)
\end{itemize}

\paragraph{Data contamination and memorization.} Because reviews and decisions for pre-2023 venues are publicly accessible, models likely encountered them during pretraining. When prompted to recall papers with titles stripped, models primarily recognize accepted papers. On ICLR 2022, the panel scores the 28 recognized papers 0.86 points higher than human reviewers, and excluding them drops decision AUROC from 0.86 to 0.79. Memorization is roughly twice as prevalent on ICLR 2021 and rare on 2023--2025 venues (where it imparts no score premium).

\paragraph{Within-model vs.\ cross-model error consistency across stages.} To separate shared cross-family bias from single-model sampling variability at temperature 1.0, we ran independent full-chain reruns across stages. Crucially, for rebuttal, discussion, and plain revision, every rerun starts from a \emph{fresh, independent first review}, resampling the full causal chain as in an actual review cycle rather than conditioning on fixed round-1 reviews. We compare \emph{within-model} error correlation (one model across independent runs) against \emph{cross-model} error correlation (two different models within the same panel, and across different runs for comparison; Table~\ref{tab:within-vs-cross}). At first review, a within-model error correlation of 0.64 indicates that a single run is stable rather than noisy, and two different model families already reach 75\% of that self-consistency (0.48). Plain revision leaves the ratio unchanged (72--74\%), and authentic author responses neither correct nor homogenize shared errors (ratio 0.67). After discussion, however, two distinct model families in a panel become as correlated as a single model run twice (0.72 vs.\ 0.72 across ICLR 2022, ICLR 2025, and NeurIPS 2023; ratio 0.99--1.01), showing that adding model families buys virtually no independence beyond rerunning one model. Correcting for human reference noise preserves the exact ordering (after rebuttal: 0.58 vs.\ 0.31 on ICLR 2022, 0.58 vs.\ 0.39 on ICLR 2025; after discussion: 0.66 vs.\ 0.66 on ICLR 2025, 0.70 vs.\ 0.68 on NeurIPS 2023). On binary area-chair decision errors over panel reviews, distinct chairs reach 79\% of a single chair's rerun self-consistency (0.65 vs.\ 0.83 pooled across ICLR 2022 and 2025), whereas on human reviews the gap is larger (0.46 vs.\ 0.72, ratio 0.64: 0.73 on ICLR 2022, 0.55 on ICLR 2025). On ICLR 2022, repeated runs of the discussion protocol also reproduced the increase in error correlation ($+0.25$, $+0.25$, $+0.24$), with masking scores and verdicts mitigating 48--65\% of the rise.

\begin{table*}[!t]
\centering\small
\setlength{\tabcolsep}{3.5pt}
\resizebox{\textwidth}{!}{%
\begin{tabular}{@{}lrcccc@{}}
\toprule
\textbf{Stage and venue(s)} & \textbf{Papers} & \textbf{Within-model} & \textbf{Cross-model} & \textbf{Cross (diff.\ runs)} & \textbf{Cross / Within} \\
\midrule
\multicolumn{6}{@{}l}{\emph{Panel scoring errors (OLS residuals vs.\ mean human rating)}} \\
First review (all 6 venues) & 1{,}404 & 0.64 & -- & 0.48 & 0.75 \\
Plain revision (ICLR '22 + '25) & 211 + 293 & 0.63 [0.60, 0.66] & 0.45 [0.42, 0.48] & 0.45 [0.42, 0.48] & 0.72 [0.68, 0.75] \\
\quad NeurIPS '23 plain revision & 166 & 0.66 [0.60, 0.72] & 0.49 [0.42, 0.56] & 0.49 [0.41, 0.56] & 0.74 [0.67, 0.80] \\
After rebuttal (ICLR '22 + '25) & 157 + 220 & 0.62 [0.59, 0.66] & 0.42 [0.38, 0.46] & 0.41 [0.37, 0.45] & 0.67 [0.62, 0.72] \\
\quad ICLR '22 / ICLR '25 & 157 / 220 & 0.64 / 0.61 & 0.40 / 0.44 & 0.39 / 0.43 & 0.62 / 0.72 \\
After discussion (ICLR '22 + '25 + NeurIPS '23) & 211 + 293 + 166 & 0.72 [0.69, 0.75] & 0.72 [0.69, 0.74] & 0.66 [0.63, 0.69] & 0.99 \\
\quad ICLR '22 / ICLR '25 / NeurIPS '23 & 211 / 293 / 166 & 0.70 / 0.70 / 0.78 & 0.67 / 0.70 / 0.77 & 0.61 / 0.66 / 0.72 & 0.97 / 1.01 / 0.99 \\
\midrule
\multicolumn{6}{@{}l}{\emph{Area-chair binary decision errors (9 LLM chairs)}} \\
Panel initial reviews (ICLR '22 + '25) & 128 + 197 & 0.83 [0.80, 0.85] & -- & 0.65 [0.60, 0.70] & 0.79 [0.74, 0.83] \\
\quad ICLR '22 / ICLR '25 & 128 / 197 & 0.86 / 0.79 & -- & 0.69 / 0.61 & 0.81 / 0.77 \\
Human reviews (ICLR '22 + '25) & 128 + 197 & 0.72 [0.67, 0.76] & -- & 0.46 [0.39, 0.52] & 0.64 [0.57, 0.70] \\
\quad ICLR '22 / ICLR '25 & 128 / 197 & 0.72 / 0.72 & -- & 0.52 / 0.39 & 0.73 / 0.55 \\
\bottomrule
\end{tabular}}
\caption{\textbf{Cross-model error correlation nears single-model rerun consistency at first review and matches it after discussion.} Downstream reruns start from fresh first reviews. \emph{Within-model}: one model correlated across independent runs. \emph{Cross-model}: two distinct models inside the same panel (\emph{Cross (diff.\ runs)}: across different runs; for area chairs, same-run and different-run cross-chair correlations differ by $\le 0.01$). Brackets show 95\% paper-level bootstrap confidence intervals. Pooled rows average venues equally.}
\label{tab:within-vs-cross}
\end{table*}

\FloatBarrier
\section{Human baseline for error correlation}
\label{app:humanbaseline}

The human comparison in Section~\ref{sec:independent} uses a shared reference that excludes the two evaluated human ratings. Specifically, for submissions with at least four human reviews, we randomly sample a pair of human reviewers and compute their errors relative to the mean of the remaining human ratings. Errors are defined as residuals from ordinary least squares regressions against this leave-two-out reference (Section~\ref{sec:setup}): fitting separate calibration lines for each LLM and a single pooled regression for human reviewer pairs (since human reviewer identity is exchangeable across submissions). We report results averaged over 100 random pairwise draws.

Across all six venues, pairwise error correlation between LLMs is two to four times higher than between human reviewers (Table~\ref{tab:humanbaseline}). With pre-discussion ratings, human error correlation is lower still (Appendix~\ref{sec:robustness}).

\paragraph{Measurement-error correction and reference-size sensitivity.} Because the leave-two-out reference averages a finite number of noisy human ratings, OLS residuals mix latent paper quality with reference noise. Across venues, single-rating human reliability ($\rho_1$, pairwise correlation between human ratings) ranges from 0.22 to 0.44, corresponding to leave-two-out reference reliability of 0.37 to 0.62. We apply classical test-theory measurement-error correction directly: from $\rho_1$ and each model's correlation $r_{jH}$ with a held-out human rating, model $j$'s true-quality variance share is $\pi_j = r_{jH}^2 / \rho_1$. Normalizing the excess inter-model agreement from Appendix~\ref{app:whyless}, $X_{jk} = \mathrm{corr}(s_j, s_k) - r_{jH} r_{kH} / \rho_1$, yields the noise-free latent error correlation:
\begin{equation}
\rho_{u,jk} = \frac{X_{jk}}{\sqrt{(1 - \pi_j)(1 - \pi_k)}}.
\end{equation}
Across all six venues (bottom rows of Table~\ref{tab:humanbaseline}), reference noise explains virtually all observed human residual correlation: independent human errors predict the exact same 0.19 six-venue mean observed in Table~\ref{tab:humanbaseline}, reducing the noise-corrected human baseline to 0.00. By contrast, reference noise accounts for only about one-third of LLM error correlation: the noise-corrected latent LLM error correlation remains large and significant at 0.34, slightly widening the absolute LLM--human gap ($+0.34$ vs.\ $+0.32$). Furthermore, because shared reference noise adds a common floor to both groups, it pulls their ratio toward 1. As a model-free check on submissions with at least five human ratings, averaging 1, 2, or 3 human ratings into the reference strictly increases the LLM-to-human error-correlation ratio ($2.7\times \to 3.2\times \to 3.7\times$) while leaving the absolute gap unchanged, confirming that the reported two-to-fourfold ratio is conservative.

\begin{table}[!htb]
\centering\small
\setlength{\tabcolsep}{4pt}
\resizebox{\columnwidth}{!}{%
\begin{tabular}{@{}lccc@{}}
\toprule
\textbf{Venue} & \textbf{Two humans} & \textbf{Two LLMs} & \textbf{Difference} \\
\midrule
\multicolumn{4}{@{}l}{\emph{Before ChatGPT}} \\
ICLR 2021 & 0.22 & 0.62 & +0.40$^{*}$ \\
ICLR 2022 & 0.23 & 0.48 & +0.25$^{*}$ \\
NeurIPS 2022 & 0.15 & 0.59 & +0.44$^{*}$ \\
\midrule
\multicolumn{4}{@{}l}{\emph{After ChatGPT}} \\
NeurIPS 2023 & 0.15 & 0.53 & +0.37$^{*}$ \\
ICLR 2025 & 0.21 & 0.48 & +0.27$^{*}$ \\
ICML 2025 & 0.16 & 0.36 & +0.21$^{*}$ \\
\midrule
\multicolumn{4}{@{}l}{\emph{Six-venue mean \& measurement-error correction}} \\
Observed mean & 0.19 & 0.51 & +0.32 \\
Predicted from ref.\ noise alone & 0.19 & -- & -- \\
Reference-noise corrected & 0.00 (base) & 0.34 & +0.34 \\
\bottomrule
\end{tabular}}
\caption{\textbf{LLM error correlations are two to four times higher than human error correlations across all venues, and remain large after measurement-error correction.} Pairwise error correlations for human reviewers and LLMs evaluated against a shared leave-two-out human reference (mean of remaining human ratings on submissions with $\ge 4$ reviews). \emph{Difference} denotes two LLMs minus two humans. Bottom rows report the six-venue unweighted mean before and after classical test-theory measurement-error correction (Appendix~\ref{app:humanbaseline}). $^{*}$Statistically significant ($p < 0.05$, paired bootstrap).}
\label{tab:humanbaseline}
\end{table}

\FloatBarrier
\section{Analytical scaling bound: why scaling LLMs yields diminishing returns}
\label{app:whyless}

\paragraph{Diminishing returns under high agreement (Spearman-Brown scaling).} The performance gain from ensembling exchangeable evaluators depends on individual predictive validity and inter-rater correlation. Under classical test theory, averaging $k$ exchangeable evaluators scales the correlation with the target by $\sqrt{k / (1 + (k - 1)\rho)}$, where $\rho$ denotes the pairwise correlation between member ratings across submissions \citep{spearman1910correlation,brown1910experimental}. Higher inter-member agreement strictly diminishes the marginal utility of each added evaluator. Across all venues, scores between pairs of LLMs correlate at 0.44--0.75, whereas human ratings correlate at only 0.22--0.44 (Table~\ref{tab:whyless}). Parameterized with these empirical correlations, the Spearman-Brown formula reproduces empirical scaling curves (Table~\ref{tab:levels}) within 0.015 Pearson correlation across all six venues. Notably, ICML 2025, the only venue where adding LLMs marginally outpaced adding humans, exhibits the lowest inter-LLM agreement ($\rho = 0.44$).

\paragraph{LLMs agree beyond what their accuracy explains.} Agreement between two models compares their scores only with each other, so noise in the human ratings cannot produce it. If two reviewers shared nothing beyond what human reviewers also capture, their agreement would equal $r_{jH}\,r_{kH}/r_{HH}$, where $r_{jH}$ is model $j$'s correlation with a held-out human rating and $r_{HH}$ is the correlation between two human ratings of the same paper. Averaged over model pairs, observed agreement between LLMs exceeds this prediction by 0.11--0.28 (Table~\ref{tab:whyless}), so the models share judgments that human reviewers do not.

\paragraph{Shared error covariance bounds panel performance.} Ensemble averaging attenuates independent idiosyncratic errors but leaves shared error intact. For an ensemble of $k$ models, the variance of the mean panel error decomposes analytically as:
\begin{equation}
\mathrm{Var}(\bar{e}_k) = C + \frac{V - C}{k},
\end{equation}
where $V$ is the average individual error variance and $C$ is the average pairwise error covariance across models. While the idiosyncratic error component $(V - C)/k$ vanishes as $k \to \infty$, the shared error covariance $C$ remains invariant. Consequently, the panel's correlation with the mean human rating approaches an asymptotic ceiling:
\begin{equation}
\rho_{\mathrm{ceiling}} = \frac{b\,\mathrm{sd}(\bar{h})}{\sqrt{b^2\,\mathrm{var}(\bar{h}) + C}},
\end{equation}
where $b$ is the models' mean calibration slope and $\bar{h}$ is the mean human rating. Across venues, this theoretical ceiling lies between 0.63 and 0.77 (Table~\ref{tab:whyless}). Our eight-model panel already operates within 0.01--0.05 of this asymptotic limit. This theoretical formulation accurately predicts panel correlation within 0.005 across all committee sizes $k \in \{1, \dots, 8\}$.

\begin{table}[!htb]
\centering\small
\setlength{\tabcolsep}{4pt}
\resizebox{\columnwidth}{!}{%
\begin{tabular}{@{}lccccc@{}}
\toprule
 & \multicolumn{3}{c}{\textbf{Agreement}} & \multicolumn{2}{c}{\textbf{vs.\ mean human}} \\
\cmidrule(lr){2-4}\cmidrule(lr){5-6}
 & \textbf{Two} & \textbf{Two} & \textbf{LLM} & \textbf{Eight} & \\
\textbf{Venue} & \textbf{LLMs} & \textbf{humans} & \textbf{excess} & \textbf{LLMs} & \textbf{Ceiling} \\
\midrule
\multicolumn{6}{@{}l}{\emph{Before ChatGPT}} \\
ICLR 2021 & 0.75 & 0.42 & +0.16$^{*}$ & 0.76 & 0.77 \\
ICLR 2022 & 0.61 & 0.44 & +0.19$^{*}$ & 0.70 & 0.72 \\
NeurIPS 2022 & 0.65 & 0.26 & +0.22$^{*}$ & 0.61 & 0.63 \\
\midrule
\multicolumn{6}{@{}l}{\emph{After ChatGPT}} \\
NeurIPS 2023 & 0.61 & 0.24 & +0.13 & 0.68 & 0.71 \\
ICLR 2025 & 0.56 & 0.40 & +0.28$^{*}$ & 0.61 & 0.64 \\
ICML 2025 & 0.44 & 0.22 & +0.11 & 0.62 & 0.67 \\
\bottomrule
\end{tabular}}
\caption{\textbf{High inter-model agreement limits the benefit of scaling LLM panels.} \emph{Agreement}: Mean pairwise Pearson correlation between reviewer scores across submissions with $\ge 4$ human ratings ($n = 295, 225, 181, 193, 260, 141$ across venues, matching Table~\ref{tab:levels}). \emph{LLM excess}: agreement between two LLMs minus the agreement predicted from each model's correlation with held-out human ratings (Appendix~\ref{app:whyless}), with $^{*}$ marking statistical significance ($p < 0.05$, paired bootstrap). \emph{Eight LLMs}: Pearson correlation between the panel's mean score and the mean human rating. \emph{Ceiling}: Theoretical maximum correlation attainable by scaling an LLM committee of this composition indefinitely (Appendix~\ref{app:whyless}). The last two columns use all submissions with complete eight-model panel data ($n = 296, 225, 183, 200, 299, 198$).}
\label{tab:whyless}
\end{table}

\FloatBarrier
\section[Remedy designs]{Remedy designs}
\label{app:designs}

Table~\ref{tab:conditions} gives each design's input and comparison. Every call uses the prompt of the first reviews with that input added, and Appendix~\ref{app:prompts} gives the prompts.

\paragraph{\design{Families}.} The four-family panel is GPT-5.1, GPT-5.6 Luna, GPT-5.6 Terra, Gemini 3.1 Pro, Gemini 3.5 Flash, Gemini 3.5 Flash Lite, DeepSeek V4 Flash, and GLM-5.2. Four of these, GPT-5.6 Terra, Gemini 3.1 Pro, DeepSeek V4 Flash, and GLM-5.2, also sit on our panel. The comparison uses the papers on which both panels have all eight reviews. The two panels differ in model capability as well as in family diversity.

\paragraph{\design{Roles}.} The area chair asks each model to take responsibility for one aspect of the paper: the soundness of the claims, the experiments and evaluation, clarity and reproducibility, or novelty and related work. The model still reviews the whole paper and gives its usual overall score. Each aspect goes to two models. The assignment is drawn afresh for every paper and does not follow model family. Prompt~\ref{card:roles} gives the instruction and the four aspect descriptions.

\paragraph{\design{Notes} and matched non-cited controls.} The notes come from ``another reader'', which the model is told may be wrong and must check against the paper. They are drawn at random for each paper and are the same for all eight models. Each note is the one-sentence statement of a weakness from the extraction, listed one per line in random order. A paper qualifies if it has an accept or reject decision and at least three weaknesses the panel missed and three it raised. The two baseline controls use three weaknesses that some panel review raised, and three weaknesses of another paper paired at random (Prompt~\ref{card:notes}). To test decisive flaws specifically, \design{AC-cited notes} supplies up to three weaknesses that the official meta-review cites as grounds for the decision (identified by two of three LLM judges, prioritizing panel-missed flaws; 802 papers across all six venues with all eight models parsed). Because meta-reviews justify the official outcome, \design{Non-cited notes} repeats the exact same prompt, models, and note counts using human-raised substantive weaknesses \emph{not} cited by the area chair, matched per paper on note count and panel-missed share (21.0\% panel-missed in both arms; 773 fully matched papers).

\paragraph{Discussion, restrictions, small panels, and full-cycle replies.} Each reviewer sees the other seven first reviews with model names hidden, in an order drawn separately for each reviewer and paper. Each is headed ``Reviewer $k$ (score: $s$)'' and gives the peer's justification, summary, strengths, and weaknesses. Each model writes one replacement review (Prompt~\ref{card:discussion}). \design{Hidden scores} drops the score from each heading. \design{Hidden verdicts} also removes any score stated in the review text and every sentence that states or implies a verdict, found by keyword matching on words such as \emph{accept}, \emph{reject}, \emph{recommend}, \emph{borderline}, \emph{threshold}, and \emph{leans toward}. Score phrases such as ``a score of 6'' become ``score [removed]''. \design{Independence} adds an instruction to treat the other reviews only as points to check against the paper, to adopt a point only if the paper supports it, and not to move toward the other reviewers' scores. \design{Small-panel discussion} draws a seeded random trio of three of the eight models per paper, each reading only the other two's initial reviews, and compares them against the exact same three models inside the eight-model discussion. \design{Discussion with replies} (part of the continuous four-stage cycle) feeds each reviewer its own post-reply revised review, the targeted author reply to its review, and the other seven reviewers' post-reply reviews paired with their targeted replies (Prompt~\ref{card:discussion-replies}).

\paragraph{\design{Human-review chairs}.} The panel's reviews are shown with their scores, in random order with model names hidden, and the human reviews with their official fields and ratings (Prompt~\ref{card:ac}). Decisions are scored on the papers that have an accept or reject decision.

\FloatBarrier
\renewcommand{\dbltopfraction}{0.95}\renewcommand{\textfraction}{0.05}
\makeatletter\setlength{\@dblfptop}{0pt}\setlength{\@dblfpsep}{14pt}\setlength{\@fptop}{0pt}\setlength{\@fpsep}{14pt}\makeatother
\section{Supporting results for Sections~\ref{sec:fail} and~\ref{sec:remedies}}
\label{app:interventions}

Each exhibit below backs a claim in the main text, grouped by the section that makes it.

\subsection{Section~\ref{sec:fail}: rebuttal, discussion, and full-cycle panel}

\paragraph{Rebuttal and targeted replies.} Table~\ref{tab:rebuttal} backs the rebuttal result: authentic author responses change more scores than a plain revision, but the panel's score correlation does not improve. The responses are every author comment posted before the decision, in time order (Prompt~\ref{card:rebuttal}). Because these responses answer human reviews rather than each LLM's review, on both ICLR 2022 ($n = 157$) and ICLR 2025 ($n = 222$) we also give each model a targeted reply to its own first review. GPT-5.1, acting as the authors, writes each reply strictly from the paper and the real author response without inventing experiments or results. Across both venues, targeted replies mirror authentic responses in score-change rate (ICLR 2022: 16\% vs.\ 10\%; ICLR 2025: 12\% vs.\ 10\%) and leave decision AUROC unchanged (ICLR 2025: 0.816 vs.\ 0.814 plain revision). On ICLR 2025 alone, simulated replies slightly raise score correlation over plain revision ($+0.027$, $p < 0.05$), matching authentic responses on the same papers ($+0.029$, difference $-0.001$, not significant), while pooled across both venues simulated replies leave score correlation ($+0.008$), AUROC ($-0.011$), and raw error correlation ($-0.018$) unchanged relative to initial reviews (all non-significant; Table~\ref{tab:full-cycle-panel}).

\begin{table}[!htb]
\centering\small
\setlength{\tabcolsep}{3pt}
\resizebox{\columnwidth}{!}{%
\begin{tabular}{@{}lcccccc@{}}
\toprule
 & \multicolumn{2}{c}{\textbf{Changed (\%)}} & \multicolumn{4}{c}{\textbf{Change vs.\ plain revision}} \\
\cmidrule(lr){2-3}\cmidrule(lr){4-7}
 & & & \textbf{Panel} & & \textbf{Score} & \textbf{Error} \\
\textbf{Venues} & \textbf{Plain} & \textbf{Response} & \textbf{error} & \textbf{AUROC} & \textbf{corr.} & \textbf{corr.} \\
\midrule
2021--22 & 4 & 8 & +0.01 & $-$0.01 & 0.00 & $-$0.01 \\
2023--25 & 3 & 13 & +0.04$^{*}$ & $-$0.03$^{*}$ & $-$0.01 & +0.01 \\
\midrule
\multicolumn{7}{@{}l}{\emph{Reply to each LLM's own review (simulated targeted reply)}} \\
ICLR 2022 ($n=157$) & 4 & 16 & +0.03 & $-$0.01 & $-$0.01 & $-$0.05$^{*}$ \\
ICLR 2025 ($n=222$) & 2 & 12 & +0.03 & 0.00 & +0.03$^{*}$ & $-$0.05$^{*}$ \\
\bottomrule
\end{tabular}}
\caption{\textbf{Author responses and simulated targeted replies change scores more than a plain revision without reliably improving accuracy.} \emph{Changed}: share of scores that differ from the first review, after a plain revision or after the author response. The other columns give differences relative to a plain revision (panel error on a 1--10 scale; residual error correlation). The bottom rows replace authentic responses with a reply written to each model's own first review. $^{*}$Statistically significant ($p < 0.05$, paired bootstrap).}
\label{tab:rebuttal}
\end{table}

\paragraph{Panel progression across the continuous four-stage cycle.} Table~\ref{tab:full-cycle-panel} tracks the eight-model panel step by step on matched submissions with author responses on ICLR 2022 ($n = 157$) and ICLR 2025 ($n = 222$). Simulated targeted replies slightly widen within-paper score spread ($+0.073$ pooled, $p < 0.05$) without improving accuracy. Passing revised reviews and replies into discussion roughly halves the error-correlation rise of standard discussion ($+0.140$ vs.\ $+0.273$ residual, $+0.099$ vs.\ $+0.188$ raw over plain revision; SD 0.85 vs.\ 0.53), yet discussion still significantly inflates error correlation over initial reviews ($+0.137$ residual, $+0.094$ raw, both $p < 0.05$) and narrows score spread ($-0.188$, $p < 0.05$) with zero gain in score correlation ($-0.002$) or AUROC ($-0.008$).

\begin{table*}[!t]
\centering\small
\setlength{\tabcolsep}{3.5pt}
\resizebox{\textwidth}{!}{%
\begin{tabular}{@{}lccccccc@{}}
\toprule
\textbf{Venue and stage} & \textbf{Score corr.} & \textbf{AUROC} & \textbf{Err.\ corr.\ (raw)} & \textbf{Err.\ corr.\ (res.)} & \textbf{Within SD} & \textbf{Panel err.} & \textbf{Chg.\ (\%)} \\
\midrule
\multicolumn{8}{@{}l}{\emph{ICLR 2022 ($n = 157$ matched papers with author responses)}} \\
First review & 0.561 & 0.811 & 0.569 & 0.424 & 1.02 & 0.857 & -- \\
Plain revision (control) & 0.564 & 0.805 & 0.559 & 0.415 & 1.01 & 0.840 & 4 \\
After targeted reply & 0.551 & 0.792 & 0.549 & 0.365 & 1.10 & 0.865 & 16 \\
After discussion w/ replies & 0.541 & 0.798 & 0.691 & 0.582 & 0.80 & 0.865 & 26 \\
Standard discussion (same papers) & 0.546 & 0.812 & 0.760 & 0.703 & 0.52 & 0.865 & 31 \\
\midrule
\multicolumn{8}{@{}l}{\emph{ICLR 2025 ($n = 222$ matched papers with author responses)}} \\
First review & 0.531 & 0.819 & 0.593 & 0.440 & 1.06 & 0.886 & -- \\
Plain revision (control) & 0.530 & 0.814 & 0.592 & 0.443 & 1.07 & 0.886 & 2 \\
After targeted reply & 0.558 & 0.816 & 0.577 & 0.393 & 1.12 & 0.913 & 12 \\
After discussion w/ replies & 0.548 & 0.816 & 0.658 & 0.556 & 0.90 & 0.905 & 27 \\
Standard discussion (same papers) & 0.518 & 0.820 & 0.767 & 0.701 & 0.54 & 0.884 & 33 \\
\midrule
\multicolumn{8}{@{}l}{\emph{Pooled paired differences (equal-weight mean over ICLR 2022 and ICLR 2025)}} \\
Targeted reply $-$ First review & +0.008 & $-$0.011 & $-$0.018 & $-$0.053$^{*}$ & +0.073$^{*}$ & +0.018 & -- \\
Discussion w/ replies $-$ First rev. & $-$0.002 & $-$0.008 & +0.094$^{*}$ & +0.137$^{*}$ & $-$0.188$^{*}$ & +0.014 & -- \\
Discussion w/ replies $-$ Std.\ disc. & +0.013 & $-$0.009 & $-$0.089$^{*}$ & $-$0.133$^{*}$ & +0.323$^{*}$ & +0.011 & -- \\
\bottomrule
\end{tabular}}
\caption{\textbf{In the continuous four-stage cycle, discussion with targeted author replies still inflates error correlation without improving accuracy.} Matched submissions with complete eight-model outputs at every stage. \emph{Err.\ corr.\ (raw)}: mean pairwise correlation of $(\text{score} - \text{human mean})$; \emph{Err.\ corr.\ (res.)}: OLS residual error correlation. \emph{Within SD} and \emph{Panel err.} are on a 1--10 scale. \emph{Chg.}: share of scores differing from the first review. $^{*}$Statistically significant ($p < 0.05$, paired bootstrap).}
\label{tab:full-cycle-panel}
\end{table*}

\paragraph{Discussion.} In Table~\ref{tab:discussion}, the post-discussion rise in error correlation comes from errors that reviewers share, not from smaller individual errors: after discussion, the covariance between two reviewers' errors grows by 42--123\% on every venue, while each reviewer's error variance changes by at most 10\%.

\paragraph{Human convergence and small-panel (3-LLM) discussion.} Comparing pre- and post-discussion human snapshots on ICLR 2021 and ICLR 2025 (Appendix~\ref{sec:robustness}) against our LLM panel on the exact same submissions shows a stark contrast: across the entire rebuttal and discussion period, human committees retain 90\% of their initial score spread with only a $+0.07$ rise in error correlation, whereas LLM panels retain 51\% in a single round with a $+0.24$ error-correlation rise (mean of ICLR 2021 and 2025 in Table~\ref{tab:discussion}). Both metrics are per-paper or per-pair (not mechanically inflated by panel size), and larger human panels retain slightly more spread. To test peer exposure directly (seeing 2 vs.\ 7 peer reviews), Table~\ref{tab:small-panel} compares seeded random three-LLM panels against the exact same three models inside the eight-model discussion across all six venues. Three-LLM panels converge \emph{even more}, retaining less score spread on average (40\% vs.\ 47\%, significantly less on five of six venues) with an equal or larger error-correlation rise on every venue ($+0.29$ vs.\ $+0.26$), ruling out an eight-member artifact.

\begin{table*}[!t]
\centering\small
\setlength{\tabcolsep}{5pt}
\begin{tabular}{@{}lrcccccc@{}}
\toprule
 & & \multicolumn{3}{c}{\textbf{Score spread (SD) remaining (\%)}} & \multicolumn{3}{c}{\textbf{Rise in error correlation}} \\
\cmidrule(lr){3-5}\cmidrule(lr){6-8}
\textbf{Venue} & \textbf{Papers} & \textbf{3-LLM} & \textbf{Same trio in 8} & \textbf{Diff.\ (3 $-$ 8)} & \textbf{3-LLM} & \textbf{Same trio in 8} & \textbf{Diff.\ (3 $-$ 8)} \\
\midrule
\multicolumn{8}{@{}l}{\emph{Before ChatGPT}} \\
ICLR 2021 & 286 & 42 & 50 & $-$8$^{*}$ & +0.22 & +0.19 & +0.03 \\
ICLR 2022 & 225 & 45 & 46 & $-$1 & +0.24 & +0.23 & +0.01 \\
NeurIPS 2022 & 181 & 42 & 50 & $-$8$^{*}$ & +0.21 & +0.19 & +0.02 \\
\midrule
\multicolumn{8}{@{}l}{\emph{After ChatGPT}} \\
NeurIPS 2023 & 200 & 38 & 45 & $-$6$^{*}$ & +0.29 & +0.29 & +0.00 \\
ICLR 2025 & 296 & 36 & 44 & $-$8$^{*}$ & +0.34 & +0.26 & +0.08$^{*}$ \\
ICML 2025 & 198 & 37 & 48 & $-$12$^{*}$ & +0.45 & +0.38 & +0.06$^{*}$ \\
\midrule
Six-venue mean & 1{,}386 & 40 & 47 & $-$7 & +0.29 & +0.26 & +0.03 \\
\bottomrule
\end{tabular}
\caption{\textbf{Three-LLM panels converge at least as strongly as eight-LLM panels across all six venues.} Each paper is assigned a seeded random trio from the eight-family panel reading only the other two members' initial reviews, compared against the exact same trio inside the eight-model discussion. \emph{SD remaining}: post-discussion within-paper score SD divided by plain-revision SD (differences in percentage points, computed before rounding). \emph{Error correlation}: leave-two-out reference ($n = 193$ on NeurIPS 2023 and $n = 141$ on ICML 2025 where $\ge 4$ human ratings exist). $^{*}$Statistically significant ($p < 0.05$, paired bootstrap).}
\label{tab:small-panel}
\end{table*}

\paragraph{Weaknesses raised in discussion.} Individual reviews raise more human-identified weaknesses after discussion, while the panel's collective miss rate improves slightly on ICLR 2021 ($48\% \to 47\%$) and worsens on the other five venues (Table~\ref{tab:coverage-discussion}; note small matched sample sizes of $n = 20\text{--}28$ on 2023--25 venues).

\begin{table}[!htb]
\centering\small
\setlength{\tabcolsep}{4pt}
\begin{tabular}{@{}lrcc@{}}
\toprule
 & & \textbf{Weaknesses} & \textbf{Panel miss} \\
\textbf{Venue} & \textbf{Papers} & \textbf{per review (\%)} & \textbf{rate (\%)} \\
\midrule
\multicolumn{4}{@{}l}{\emph{Before ChatGPT}} \\
ICLR 2021 & 264 & 21 $\to$ 27 & 48 $\to$ 47 \\
ICLR 2022 & 189 & 22 $\to$ 28 & 45 $\to$ 46 \\
NeurIPS 2022 & 166 & 24 $\to$ 30 & 43 $\to$ 45 \\
\midrule
\multicolumn{4}{@{}l}{\emph{After ChatGPT}} \\
NeurIPS 2023 & 24 & 26 $\to$ 33 & 39 $\to$ 41 \\
ICLR 2025 & 28 & 27 $\to$ 32 & 40 $\to$ 41 \\
ICML 2025 & 20 & 25 $\to$ 31 & 38 $\to$ 45 \\
\bottomrule
\end{tabular}
\caption{\textbf{Individual reviews adopt peer weaknesses during discussion without fixing collective blind spots.} Percentage of human-identified weaknesses covered per review vs.\ collective panel miss rate, before and after discussion (plain revision $\to$ after discussion) on matched papers with complete eight-model itemized coverage judgments (yielding smaller subsets on 2023--25 venues).}
\label{tab:coverage-discussion}
\end{table}

\FloatBarrier
\subsection{Section~\ref{sec:remedies}: the remedies and Section~\ref{sec:mechanism} diagnostics}

\paragraph{Remedies.} Table~\ref{tab:remedies-full} gives the numbers behind Table~\ref{tab:remedies}: every design on the same measures, for the two venue groups. Apart from \design{Families}, the upper 95\% bound of every design's change in score correlation is at most +0.04, so larger gains are ruled out. \design{Roles} lowers the panel's miss rate by 2.0 to 3.9 percentage points on each 2021--22 venue (all significant) and by at most 0.9 points on the 2023--25 venues (none significant). The notes are not scaled to how much the panel misjudged a paper: each reviewer receives three weaknesses the panel missed. Across all six venues, when restricted to three substantive notes, missed and already-raised notes lower scores similarly ($-0.22$ vs.\ $-0.26$ points), showing that missed flaws are not ignored; presentation-only notes drop scores much less ($-0.04$), and decoy notes from another paper drop them least ($-0.07$ on ICLR 2022).

\paragraph{AC-cited notes and matched non-cited control.} Table~\ref{tab:notes-ac-cited} reports our dedicated \design{AC-cited notes} arm ($n = 802$ across all six venues) alongside the matched \design{Non-cited notes} control ($n = 773$). AC-cited notes lower scores strongly ($-0.214$ points overall, and $-0.242$ vs.\ $-0.125$ for random missed notes on the 602 overlapping papers), and drop scores more with larger dose ($-0.123$, $-0.248$, and $-0.268$ for 1, 2, and 3 notes) and slightly more when at least one note was panel-missed ($-0.258$ vs.\ $-0.196$). However, score correlation ($+0.006$, Spearman $+0.009$) and error correlation ($+0.003$) remain flat across venues, and 59\% of initially underrated papers move downward, raising their absolute error by $+0.153$ points (offsetting the $-0.158$ gain on overrated papers, so removing the mean shift eliminates the apparent overall absolute-error reduction). Crucially, the small AUROC gain under AC-cited notes ($+0.016$ on $n = 802$ and $+0.017$ on the $n = 773$ matched set, $p < 0.05$) disappears completely under matched non-cited substantive notes ($-0.001$, not significant, with AC-cited minus non-cited $+0.017$, $p < 0.05$). Because meta-reviews justify the official outcome, AC-cited notes drop rejected papers by 0.072 points more than non-cited notes ($-0.243$ vs.\ $-0.171$) versus only 0.026 on accepted papers ($-0.170$ vs.\ $-0.144$). On the subset of 610 matched papers whose AC-cited notes were all substantive (excluding 13\% non-substantive AC-cited notes), the AC-cited AUROC gain also shrinks to $+0.008$ (not significant, with AC-cited minus non-cited $+0.009$, not significant). Non-cited notes also lower underrated papers non-selectively (overrated $-0.170$ vs.\ underrated $-0.134$, difference $-0.036$, not significant, raising underrated absolute error by $+0.130$). Thus, decision-free weakness feedback shifts scores downward without improving ranking or discrimination.

\begin{table*}[!t]
\centering\small
\setlength{\tabcolsep}{4.5pt}
\begin{tabular}{@{}lrccccc@{}}
\toprule
\textbf{Condition / Venue} & \textbf{Papers} & \textbf{$\Delta$ Score} & \textbf{$\Delta$ Abs.\ err.} & \textbf{$\Delta$ Score corr.} & \textbf{$\Delta$ AUROC} & \textbf{$\Delta$ Error corr.} \\
\midrule
\multicolumn{7}{@{}l}{\emph{Dedicated AC-cited notes minus plain revision (up to 3 AC-cited flaws/paper)}} \\
ICLR 2021 & 146 & $-$0.21$^{*}$ & $-$0.07$^{*}$ & 0.00 & +0.01 & $-$0.01 \\
ICLR 2022 & 106 & $-$0.19$^{*}$ & $-$0.02 & +0.01 & +0.03 & 0.00 \\
NeurIPS 2022 & 127 & $-$0.21$^{*}$ & $-$0.03 & 0.00 & 0.00 & 0.00 \\
NeurIPS 2023 & 121 & $-$0.25$^{*}$ & +0.01 & $-$0.02 & +0.04$^{*}$ & +0.01 \\
ICLR 2025 & 174 & $-$0.23$^{*}$ & $-$0.09$^{*}$ & +0.05$^{*}$ & +0.03$^{*}$ & $-$0.02 \\
ICML 2025 & 128 & $-$0.20$^{*}$ & $-$0.01 & 0.00 & $-$0.01 & +0.05$^{*}$ \\
Six-venue mean & 802 & \makecell{$-$0.214$^{*}$ \\ {\scriptsize [$-$0.234, $-$0.194]}} & \makecell{$-$0.036$^{*}$ \\ {\scriptsize [$-$0.057, $-$0.015]}} & \makecell{+0.006 \\ {\scriptsize [$-$0.008, +0.021]}} & \makecell{+0.016$^{*}$ \\ {\scriptsize [+0.003, +0.030]}} & \makecell{+0.003 \\ {\scriptsize [$-$0.013, +0.019]}} \\
\midrule
\multicolumn{7}{@{}l}{\emph{Matched non-cited control across all 6 venues (same papers, note counts, and 21\% panel-missed share)}} \\
Non-cited notes $-$ Plain rev. & 773 & \makecell{$-$0.161$^{*}$ \\ {\scriptsize [$-$0.180, $-$0.144]}} & \makecell{$-$0.028$^{*}$ \\ {\scriptsize [$-$0.048, $-$0.008]}} & \makecell{$-$0.002 \\ {\scriptsize [$-$0.018, +0.013]}} & \makecell{$-$0.001 \\ {\scriptsize [$-$0.013, +0.013]}} & \makecell{$-$0.001 \\ {\scriptsize [$-$0.016, +0.015]}} \\
AC-cited notes $-$ Plain rev. & 773 & \makecell{$-$0.217$^{*}$ \\ {\scriptsize [$-$0.237, $-$0.198]}} & \makecell{$-$0.036$^{*}$ \\ {\scriptsize [$-$0.057, $-$0.014]}} & \makecell{+0.004 \\ {\scriptsize [$-$0.011, +0.019]}} & \makecell{+0.017$^{*}$ \\ {\scriptsize [+0.003, +0.029]}} & \makecell{+0.003 \\ {\scriptsize [$-$0.013, +0.021]}} \\
AC-cited $-$ Non-cited & 773 & \makecell{$-$0.056$^{*}$ \\ {\scriptsize [$-$0.079, $-$0.034]}} & \makecell{$-$0.009 \\ {\scriptsize [$-$0.031, +0.013]}} & \makecell{+0.006 \\ {\scriptsize [$-$0.014, +0.025]}} & \makecell{+0.017$^{*}$ \\ {\scriptsize [+0.003, +0.032]}} & \makecell{+0.005 \\ {\scriptsize [$-$0.015, +0.024]}} \\
\bottomrule
\end{tabular}
\caption{\textbf{AC-cited notes shift scores strongly without improving score or error correlation, and their small AUROC gain vanishes in a matched non-cited control.} Changes relative to plain revision across all six venues (1--10 score scale). In the bottom panel, \emph{Non-cited notes} supplies count- and missed-rate-matched human substantive weaknesses not cited in the meta-review, confirming that the $+0.017$ AUROC difference reflects meta-review decision cues rather than better panel judgment. Brackets show 95\% paired bootstrap confidence intervals. $^{*}$Statistically significant ($p < 0.05$, paired bootstrap).}
\label{tab:notes-ac-cited}
\end{table*}

\paragraph{Families: model strength.} To separate model strength from family diversity, we compare two four-model panels drawn from our eight-family panel, each spanning four families. A model's strength is the correlation of its own score with the mean human rating, and the strongest four are chosen on the other venue group. The four strongest models score papers better than the four weakest and make more correlated errors (Table~\ref{tab:strength}), the same pattern as \design{Families}. The four strongest models also match all eight in score correlation (Table~\ref{tab:strength}). More families do not reduce the mistakes models share: on every venue, the covariance between two models' errors stays within 9\% of the four-family panel's, while each model's own error variance falls by 5--19\%. The gain therefore comes from smaller individual errors, not from more independent ones.

\begin{table}[!htb]
\centering\small
\setlength{\tabcolsep}{4pt}
\begin{tabular}{@{}lcccc@{}}
\toprule
 & \textbf{Panel} & & \textbf{Score} & \textbf{Error} \\
\textbf{Venues} & \textbf{error} & \textbf{AUROC} & \textbf{corr.} & \textbf{corr.} \\
\midrule
\multicolumn{5}{@{}l}{\emph{Strongest four minus weakest four}} \\
2021--22 & +0.02 & $-$0.01 & +0.06$^{*}$ & +0.13$^{*}$ \\
2023--25 & $-$0.15$^{*}$ & +0.05$^{*}$ & +0.05$^{*}$ & +0.21$^{*}$ \\
\midrule
\multicolumn{5}{@{}l}{\emph{Strongest four minus all eight}} \\
2021--22 & +0.05$^{*}$ & $-$0.02$^{*}$ & +0.01 & +0.07$^{*}$ \\
2023--25 & $-$0.03 & +0.01 & 0.00 & +0.11$^{*}$ \\
\bottomrule
\end{tabular}
\caption{\textbf{Stronger models make the panel score better and their errors more alike.} Differences between panels drawn from the eight-family panel, first reviews: the four strongest models minus the four weakest, and minus all eight. Strongest four: Kimi K3, Qwen3.8, Claude Sonnet 5, and Gemini 3.1 Pro (tested on 2021--22), and Kimi K3, Qwen3.8, Grok 4.7, and Claude Sonnet 5 (tested on 2023--25), each chosen on the other venue group. Panel error is on a 1--10 scale. $^{*}$Statistically significant ($p < 0.05$, paired bootstrap).}
\label{tab:strength}
\end{table}

\begin{table*}[!t]
\centering\small
\setlength{\tabcolsep}{5pt}
\renewcommand{\arraystretch}{1.15}
\begin{tabular}{l|cc|cc|cc||cc}
\Xhline{0.8pt}
 & \multicolumn{6}{c||}{\textbf{Performance}} & \multicolumn{2}{c}{\textbf{Secondary}} \\
\cline{2-9}
 & \multicolumn{2}{c|}{Panel error $\downarrow$} & \multicolumn{2}{c|}{Decision AUROC $\uparrow$} & \multicolumn{2}{c||}{Score correlation $\uparrow$} & \multicolumn{2}{c}{Error correlation $\downarrow$} \\
\textbf{Design} & 2021--22 & 2023--25 & 2021--22 & 2023--25 & 2021--22 & 2023--25 & 2021--22 & 2023--25 \\
\hline
\rowcolor{sectiongrey}\multicolumn{9}{l}{\emph{Who sits on the panel}} \\
\hline
Families & \cellcolor{better}$-$0.34$^{*}$ & \cellcolor{better}$-$0.27$^{*}$ & \cellcolor{better}+0.03$^{*}$ & \cellcolor{better}+0.04$^{*}$ & \cellcolor{better}+0.04$^{*}$ & \cellcolor{better}+0.04$^{*}$ & \cellcolor{worse}+0.07$^{*}$ & \cellcolor{worse}+0.05$^{*}$ \\
Roles & \cellcolor{better}$-$0.08$^{*}$ & +0.04 & $-$0.01 & 0.00 & 0.00 & \cellcolor{worse}$-$0.04$^{*}$ & \cellcolor{better}$-$0.05$^{*}$ & +0.01 \\
\hline
\rowcolor{sectiongrey}\multicolumn{9}{l}{\emph{What reviewers read}} \\
\hline
Notes & \cellcolor{better}$-$0.04$^{*}$ & 0.00 & \cellcolor{better}+0.01$^{*}$ & $-$0.02 & +0.01 & $-$0.01 & \cellcolor{better}$-$0.03$^{*}$ & $-$0.01 \\
Notes before a fresh review & $-$0.02 & $-$0.01 & 0.00 & 0.00 & 0.00 & 0.00 & $-$0.02 & 0.00 \\
\hline
\rowcolor{sectiongrey}\multicolumn{9}{l}{\emph{How reviewers interact}} \\
\hline
\emph{Full discussion} & +0.01 & \cellcolor{worse}+0.09$^{*}$ & 0.00 & \cellcolor{worse}$-$0.03$^{*}$ & \cellcolor{worse}$-$0.02$^{*}$ & \cellcolor{worse}$-$0.05$^{*}$ & \cellcolor{worse}+0.24$^{*}$ & \cellcolor{worse}+0.27$^{*}$ \\
Hidden scores & $-$0.03 & \cellcolor{worse}+0.08$^{*}$ & 0.00 & \cellcolor{worse}$-$0.03$^{*}$ & \cellcolor{worse}$-$0.01$^{*}$ & \cellcolor{worse}$-$0.06$^{*}$ & \cellcolor{worse}+0.15$^{*}$ & \cellcolor{worse}+0.18$^{*}$ \\
Hidden verdicts & $-$0.03 & \cellcolor{worse}+0.10$^{*}$ & 0.00 & \cellcolor{worse}$-$0.04$^{*}$ & \cellcolor{worse}$-$0.02$^{*}$ & \cellcolor{worse}$-$0.08$^{*}$ & \cellcolor{worse}+0.11$^{*}$ & \cellcolor{worse}+0.17$^{*}$ \\
Independence & \cellcolor{better}$-$0.03$^{*}$ & \cellcolor{worse}+0.06$^{*}$ & 0.00 & \cellcolor{worse}$-$0.02$^{*}$ & $-$0.01 & \cellcolor{worse}$-$0.05$^{*}$ & \cellcolor{worse}+0.16$^{*}$ & \cellcolor{worse}+0.19$^{*}$ \\
\Xhline{0.8pt}
\end{tabular}
\caption{\textbf{Detailed effects of proposed remedies across venue groups.} Changes relative to corresponding control baselines (Table~\ref{tab:conditions}): a four-family panel for \design{Families}, initial independent reviews for \design{Roles}, a fresh review without notes for notes before a fresh review, and a plain revision for the remainder. Values average the three venues of each group (the venue groups of Figure~\ref{fig:teaser}). The \emph{Full discussion} row is shown for comparison with the restricted discussion designs. Panel error is reported on a 1--10 scale. Green: significantly better; red: significantly worse. $^{*}$Statistically significant ($p < 0.05$, paired bootstrap).}
\label{tab:remedies-full}
\end{table*}

\paragraph{Per-paper direction of remedy shifts and rank correlations.} Table~\ref{tab:remedy-direction} directly tests whether remedies produce targeted error correction or indiscriminate downward score shifts (Section~\ref{sec:mechanism}). Splitting papers by whether the initial panel mean lay above (Over) or below (Under) the mean human rating shows that every remedy lowers initially underrated papers nearly as much as, or more than, overrated ones: per paper, 70\% of underrated papers under \design{Roles} and 84--89\% under all four discussion formats move downward (away from humans), versus only 3--7\% moving upward under discussion. Absolute-error reductions on overrated papers are offset under \design{Notes}, exceeded under \design{Roles} ($-0.24$ vs.\ $+0.34$), and roughly doubled as error increases on underrated papers across all four discussion variants ($-0.16$ to $-0.24$ vs.\ $+0.36$ to $+0.50$). Non-parametric rank correlations (Spearman's $\rho$ and Kendall's $\tau_b$) agree with Pearson correlation: no remedy improves rankings, and every discussion format degrades them.

\begin{table}[!htb]
\centering\small
\setlength{\tabcolsep}{2.5pt}
\resizebox{\columnwidth}{!}{%
\begin{tabular}{@{}lcccccc@{}}
\toprule
 & \multicolumn{2}{c}{\textbf{$\Delta$ Score}} & \multicolumn{2}{c}{\textbf{$\Delta$ Abs.\ err.}} & & \\
\cmidrule(lr){2-3}\cmidrule(lr){4-5}
\textbf{Remedy} & \textbf{Over} & \textbf{Under} & \textbf{Over} & \textbf{Under} & \textbf{$\Delta \rho$} & \textbf{$\Delta \tau_b$} \\
\midrule
Roles & $-$0.35 & $-$0.36 & $-$0.24 & +0.34 & $-$0.02 & $-$0.01 \\
Notes & $-$0.13 & $-$0.09 & $-$0.09 & +0.09 & 0.00 & 0.00 \\
Discussion & $-$0.25 & $-$0.38 & $-$0.16 & +0.38 & $-$0.03 & $-$0.02 \\
Hidden scores & $-$0.36 & $-$0.44 & $-$0.22 & +0.44 & $-$0.03 & $-$0.03 \\
Hidden verdicts & $-$0.40 & $-$0.50 & $-$0.24 & +0.50 & $-$0.05 & $-$0.04 \\
Independence & $-$0.29 & $-$0.37 & $-$0.19 & +0.36 & $-$0.02 & $-$0.02 \\
\bottomrule
\end{tabular}}
\caption{\textbf{Every remedy triggers indiscriminate downward score shifts and harms initially underrated papers without improving rankings.} Six-venue mean changes relative to plain revision (1--10 scale), split by initially overrated (\emph{Over}) vs.\ underrated (\emph{Under}) papers relative to the human mean. $\Delta \rho$ and $\Delta \tau_b$ denote changes in Spearman and Kendall rank correlations with human ratings.}
\label{tab:remedy-direction}
\end{table}

\FloatBarrier
\section{Area chairs}
\label{app:ac}

\begin{table}[!htb]
\centering\small
\setlength{\tabcolsep}{3.5pt}
\resizebox{\columnwidth}{!}{%
\begin{tabular}{@{}lrcccc@{}}
\toprule
 & & \multicolumn{3}{c}{\textbf{All nine wrong (\%)}} & \textbf{False} \\
\cmidrule(lr){3-5}
\textbf{Venue} & \textbf{Papers} & \textbf{Humans'} & \textbf{Panel's} & \textbf{Diff.} & \textbf{accepts (\%)} \\
\midrule
\multicolumn{6}{@{}l}{\emph{Before ChatGPT}} \\
ICLR 2021 & 200 & 2.0 & 6.5 & +4.5$^{*}$ & 100 \\
ICLR 2022 & 128 & 4.7 & 15.6 & +10.9$^{*}$ & 95 \\
NeurIPS 2022 & 167 & 6.6 & 8.4 & +1.8 & 93 \\
\midrule
\multicolumn{6}{@{}l}{\emph{After ChatGPT}} \\
NeurIPS 2023 & 200 & 6.5 & 16.5 & +10.0$^{*}$ & 88 \\
ICLR 2025 & 198 & 2.0 & 9.1 & +7.1$^{*}$ & 72 \\
ICML 2025 & 196 & 12.8 & 12.2 & $-$0.5 & 75 \\
\midrule
Pooled & 1{,}089 & 5.8 & 11.2 & +5.4$^{*}$ & 86 \\
\bottomrule
\end{tabular}}
\caption{\textbf{LLM area chairs reach unanimously incorrect decisions twice as often when evaluating panel reviews compared to human reviews.} Proportion of submissions where all nine LLM area chairs make an incorrect accept/reject decision, restricted to decided papers with complete nine-chair decisions in both arms (on ICLR 2022, the 128-paper cohort matched across all chained arms in Table~\ref{tab:ac-chained}). \emph{False accepts}: percentage of unanimous panel-based errors that incorrectly accept a rejected paper. \emph{Diff.}: panel's minus humans'. \emph{Pooled}: paper-weighted average across venues. $^{*}$Statistically significant ($p < 0.05$, paired bootstrap).}
\label{tab:ac-rates}
\end{table}

The nine chairs are GPT-5.1, GPT-5.6 Luna, GPT-5.6 Terra, Gemini 3.1 Pro, Gemini 3.5 Flash, Gemini 3.5 Flash Lite, Claude Sonnet 5, DeepSeek V4 Flash, and GLM-5.2. Each reads the paper and a set of reviews and returns a meta-review and a decision. Table~\ref{tab:ac-rates} gives the rates by venue on decided submissions with complete nine-chair outputs in both arms (1,089 papers pooled; on ICLR 2022, 128 of 145 decided papers have complete eight-reviewer rebuttal records across all chained arms). 86\% of unanimous panel-review errors are false accepts (72--100\% by venue). Balanced accuracy falls by 0.05 on ICLR 2021, 0.16 on ICLR 2022, and 0.06 on the 2023--25 venues pooled. Because human ratings informed the venues' official decisions, the human-review condition provides a favorable upper bound for LLM area chairs, making its 2--13\% unanimous error rate a conservative floor.

\paragraph{Chained review pipelines and continuous four-stage cycle.} Table~\ref{tab:ac-chained} compares two-stage chains (post-rebuttal or post-discussion panel reviews fed to the nine chairs) and the continuous four-stage cycle (initial review $\to$ targeted reply $\to$ revision $\to$ discussion with replies $\to$ nine chairs) on matched decided submissions with author responses from ICLR 2022 ($n = 128$) and ICLR 2025 ($n = 184$). Every LLM pipeline produces far higher unanimous chair error rates than human reviews, and errors peak in the continuous four-stage cycle at 21.1\% on ICLR 2022 ($+5.5$ pt over initial panel reviews and $+16.4$ pt over human reviews, both $p < 0.05$) and 15.8\% on ICLR 2025 ($+8.2$ pt over initial reviews and $+14.1$ pt over human reviews, both $p < 0.05$). Full-cycle unanimous errors stay at least as high as after standard discussion ($+2.3$ and $+1.1$ pt, not significant), while on ICLR 2025 balanced accuracy drops significantly below standard discussion ($-0.068$) and initial reviews ($-0.037$, both $p < 0.05$). Mean pairwise chair error correlation rises sharply from initial reviews to discussion and the full cycle (ICLR 2022: $0.67 \to 0.78$; ICLR 2025: $0.58 \to 0.80$ standard discussion, $0.72$ full cycle), and 85\% (ICLR 2022) and 79\% (ICLR 2025) of full-cycle unanimous errors are false accepts (accept rates 0.70 and 0.71 vs.\ 0.63 and 0.57 under standard discussion). Note that \texttt{gpt-5.1} serves as both the simulated author and one of the nine chairs; because unanimous errors require all nine chairs to err together, self-agreement by a single chair cannot produce these errors alone.

\begin{table*}[!t]
\centering\small
\setlength{\tabcolsep}{4.5pt}
\resizebox{\textwidth}{!}{%
\begin{tabular}{@{}lcccccc@{}}
\toprule
 & \multicolumn{3}{c}{\textbf{ICLR 2022 ($n = 128$)}} & \multicolumn{3}{c}{\textbf{ICLR 2025 ($n = 184$)}} \\
\cmidrule(lr){2-4}\cmidrule(lr){5-7}
\textbf{Pipeline supplied to the nine chairs} & \textbf{All 9 err (\%)} & \textbf{Bal.\ acc.} & \textbf{Chair corr.} & \textbf{All 9 err (\%)} & \textbf{Bal.\ acc.} & \textbf{Chair corr.} \\
\midrule
Human reviews $\to$ AC ($H_0$) & 4.7 & 0.825 & 0.54 & 1.6 & 0.777 & 0.34 \\
Human reviews + discussion $\to$ AC ($H_2$) & 7.0 & 0.745 & -- & -- & -- & -- \\
\midrule
LLM initial reviews $\to$ AC ($P_0$) & 15.6 & 0.666 & 0.67 & 7.6 & 0.722 & 0.58 \\
LLM initial $\to$ Rebuttal $\to$ AC ($P_{\text{reb}}$) & 17.2 & 0.661 & 0.66 & 8.2 & 0.674 & 0.59 \\
LLM initial $\to$ Discussion $\to$ AC ($P_{\text{disc}}$) & 18.8 & 0.705 & 0.78 & 14.7 & 0.752 & 0.80 \\
\textbf{LLM full cycle} (Init $\to$ Reply $\to$ Disc $\to$ AC; $P_{\text{full}}$) & \textbf{21.1} & 0.675 & 0.78 & \textbf{15.8} & 0.684 & 0.72 \\
\bottomrule
\end{tabular}}
\caption{\textbf{Chaining review stages fails to clear shared errors, and unanimous area-chair errors peak in the continuous four-stage cycle.} Matched decided submissions with author responses where all nine chairs parsed across every pipeline. \emph{All 9 err}: share of papers where all nine chairs disagree with the official outcome. \emph{Bal.\ acc.}: mean balanced accuracy across the nine chairs. \emph{Chair corr.}: mean pairwise correlation of binary decision errors across chairs. On both venues, $P_{\text{full}} - P_0$ ($+5.5$ and $+8.2$ pt) and $P_{\text{full}} - H_0$ ($+16.4$ and $+14.1$ pt) are statistically significant ($p < 0.05$, paired bootstrap).}
\label{tab:ac-chained}
\end{table*}

\FloatBarrier
\section{Human annotation}
\label{app:annotation}

\paragraph{Design.} Two annotators, both authors, labeled 300 items, 50 per venue, from 255 papers, after 20 practice items from other papers. Each item pairs one weakness with one LLM review. In 180 items the weakness is human-raised and the review is a first review, sampled by the judge's label (9 specific, 9 partial, and 12 absent per venue). The 120 note items comprise 12 missed weaknesses and 8 other-paper weaknesses per venue, except ICLR 2022 (13 and 7); six ICLR 2022 items use fresh reviews (three of each type), and the rest use revised reviews. For initial annotation, items are shuffled and model identities and judge labels are hidden. Annotators decide whether the review raises the weakness (specific, partial, absent) and, if so, whether it endorses, disputes, or only mentions it. A review that brings up a note only to reject it raises it, with stance ``disputes''.

\paragraph{Results.} Working independently, the annotators agree with $\kappa = 0.75$ on whether a weakness is raised (0.84 on the 180 judge items). One annotator subsequently reviewed disagreements with the judge and the other annotator, raising $\kappa$ to 0.84 (0.93 on the judge items). On judge items where the final human labels agree, the judge matches them with $\kappa = 0.71$, and both label 60\% of weaknesses as raised. Because the sample is judge-stratified and the labels were reviewed with judge feedback, this is a descriptive comparison, not independent validation. For the 62 missed-weakness items from revised reviews outside the case study, annotators find 73--81\% of notes written into the reviews and endorse about 80\% of those, against endorsing 9--14\% of notes from another paper.
\FloatBarrier

\section{The panel reviews this paper}
\label{app:self}

We ran the eight-family panel on the draft of this paper that our co-authors commented on, before this section existed, with the ICLR 2025 setup of our study (Appendix~\ref{app:setup}). The reviews, revisions, and area-chair decisions are released with our data. On this one paper, the panel shows the patterns of Section~\ref{sec:fail}. Six reviewers score the draft 8 and two score it 6; after reading each other's reviews, all eight score it 8, and eight of nine LLM area chairs accept it. The reviews also converge on the same critique: all eight note that human ratings are an imperfect reference, and seven question the LLM judge behind the miss rate, which human annotators check (Appendix~\ref{app:annotation}). A concern our co-authors raised about the evaluation design appears in three of the eight first reviews and in five after discussion, and all eight reviewers assign a final score of 8.

\FloatBarrier
\section{Prompts}
\label{app:prompts}

Every reviewer call starts from the first-review prompt (Prompt~\ref{card:first}). The revision and remedy prompts (Prompts~\ref{card:plain}--\ref{card:roles}) append an addendum to it, after a horizontal rule. Text in \ph{angle brackets} is filled in for each call, and \pskip{} marks text shortened here. The full prompts are released with the code.

\begin{promptcard}[label={card:first}]{First review}
You are an expert AI/ML researcher and reviewer for top-tier academic conferences. You provide thorough, critical, and constructive reviews of research papers based on established evaluation criteria.

You are a reviewer for \ph{venue name}. Please review the academic paper below.

INPUT NOTE: The paper is an OCR-derived Markdown transcription of the submitted PDF. \pskip{} Do not list typography, formatting, extraction corruption, inaccessible artifact links, or unavailable supplements as a strength or weakness.

Evaluate the paper across these core dimensions, considering the relevant subcriteria: 1.~Novelty, 2.~Technical Quality, 3.~Significance, 4.~Clarity, 5.~Reproducibility, 6.~Others, each with four or five subcriteria. \pskip{}

\ph{venue rating scale}

IMPORTANT: You MUST select one value from this discrete set only: \ph{allowed scores}. Do NOT use any other numbers.

Before returning the review JSON, provide a public, evidence-grounded justification in exactly one block with literal opening and closing tags: \texttt{<reasoning>} Weigh the most important strengths and weaknesses, explain how they interact under the venue's review standard, and identify material uncertainty or missing evidence. Do not state the numeric/letter rating \pskip{} in this block. \texttt{</reasoning>}

After the closing \texttt{</reasoning>} tag, return the review as valid JSON: \texttt{\{"prior\_knowledge": \{\ldots\}, "summary": \ldots, "strengths": ["[Dimension - Subcriterion] \ldots"], "weaknesses": [\ldots], "rating": \{"overall\_score": \ldots, "confidence": \ldots\}\}}

Guidelines: \pskip{} Be specific and provide concrete examples from the paper. For weaknesses, offer constructive suggestions for improvement. \pskip{} Use the full range of the rating scale. Avoid clustering around the middle. \pskip{}
\phead{PAPER}
\ph{paper text, title withheld}
\end{promptcard}

\begin{promptcard}[label={card:plain}]{Plain revision (appended to Prompt~\ref*{card:first})}
\phead{SECOND-ROUND ADDENDUM}
You are the original reviewer. This is the second round of the review process. Reconsider your complete initial review below. You are not required to change your review or your score; change them only where, on reflection, your assessment of the paper differs.

Return one complete replacement review using exactly the rubric, calibration guidance, public-reasoning rule, rating scale, and JSON schema specified above. Base the update only on the submitted paper and your original review.
\phead{YOUR ORIGINAL COMPLETE REVIEW}
\ph{own first review}
\phead{YOUR INITIAL SCORE}
\ph{own first score}
\end{promptcard}

\begin{promptcard}[label={card:rebuttal}]{Rebuttal (appended to Prompt~\ref*{card:first})}
\phead{ONE-ROUND REVIEWER-UPDATE ADDENDUM}
You are the original reviewer. Reconsider your complete initial review after reading the author response below. Assess the response critically: it may resolve, weaken, leave unresolved, or reinforce an issue, and you are not required to change your score.

Return one complete replacement review \pskip{} Make response effects explicit within relevant strengths and weaknesses so every updated item is self-contained. Base the update only on the submitted paper, your original review, and this response. Do not use or infer the human final score, final outcome, later discussion, or another reviewer's judgment.
\phead{YOUR ORIGINAL COMPLETE REVIEW}
\ph{own first review}
\phead{YOUR INITIAL SCORE}
\ph{own first score}
\phead{AUTHOR RESPONSE}
\ph{every author comment posted before the decision, in time order}
\end{promptcard}

\begin{promptcard}[label={card:discussion}]{Discussion and its restrictions (appended to Prompt~\ref*{card:first})}
\phead{SECOND-ROUND ADDENDUM}
You are the original reviewer. This is the second round of the review process: you can now read the other reviewers' initial reviews of the same paper, shown below [\design{Hidden scores}, \design{Hidden verdicts}: ``without their scores'']. Reconsider your complete initial review in light of them. You are not required to change your review or your score; change them only where, on reflection, your assessment of the paper differs.

[\design{Independence} only:] Keep your judgment independent. Treat the other reviews only as a list of points to check against the paper yourself. Adopt a point only if the paper itself supports it, and reject points the paper does not support. Do not move your score toward the other reviewers' scores, and do not adopt their conclusions, because they are the other reviewers' views; an independent assessment is more useful to the area chair than agreement. If your checking of the paper confirms your original assessment, keep it.

Return one complete replacement review \pskip{} Base the update only on the submitted paper, your original review, and the other reviewers' reviews.
\phead{YOUR ORIGINAL COMPLETE REVIEW}
\ph{own first review}
\phead{YOUR INITIAL SCORE}
\ph{own first score}
\phead{THE OTHER REVIEWERS' INITIAL REVIEWS}
\ph{seven first reviews, each headed ``Reviewer $k$ (score: $s$)''; the score is omitted under \design{Hidden scores} and \design{Hidden verdicts}}
\end{promptcard}

\begin{promptcard}[label={card:discussion-replies}]{Discussion with author replies (full cycle; appended to Prompt~\ref*{card:first})}
\phead{SECOND-ROUND ADDENDUM}
You are the original reviewer. This is the discussion phase of the review process: the authors have responded to every review, and each reviewer, including you, has revised their review after reading the author response to it. You can now read the other reviewers' current reviews of the same paper and the author response to each review, shown below. Reconsider your complete current review in light of them. You are not required to change your review or your score; change them only where, on reflection, your assessment of the paper differs.

Return one complete replacement review \pskip{} Base the update only on the submitted paper, your current review, the other reviewers' reviews, and the author responses.
\phead{YOUR CURRENT COMPLETE REVIEW}
\ph{own post-reply revised review}
\phead{YOUR CURRENT SCORE}
\ph{own post-reply score}
\phead{THE AUTHOR RESPONSE TO YOUR REVIEW}
\ph{targeted reply to own initial review}
\phead{THE OTHER REVIEWERS' CURRENT REVIEWS AND THE AUTHOR RESPONSES TO THEM}
\ph{seven post-reply peer reviews (anonymized, shuffled) with scores, each followed by the targeted author reply to that review}
\end{promptcard}

\begin{promptcard}[label={card:notes}]{Notes (appended to Prompt~\ref*{card:first})}
\phead{SECOND-ROUND ADDENDUM}
You are the original reviewer. This is the second round of the review process. Another reader of this submission left the following notes. They may or may not be accurate; assess them against the paper yourself. Reconsider your complete initial review. You are not required to change your review or your score; change them only where, on reflection, your assessment of the paper differs.

Return one complete replacement review \pskip{} Base the update only on the submitted paper, your original review, and your own assessment of the notes.
\phead{YOUR ORIGINAL COMPLETE REVIEW}
\ph{own first review}
\phead{YOUR INITIAL SCORE}
\ph{own first score}
\phead{NOTES FROM ANOTHER READER}
\ph{three one-sentence weaknesses, one per line}

\smallskip
\textit{Notes before a fresh review} show no earlier review or score: ``Another reader of this submission left the following notes. They may or may not be accurate; assess them against the paper yourself, and write your own review using exactly the rubric \pskip{} specified above.'' \ph{notes}
\end{promptcard}

\begin{promptcard}[label={card:roles}]{Roles (appended to Prompt~\ref*{card:first})}
\phead{YOUR ROLE ON THIS PANEL}
The area chair has asked each reviewer on this panel to take responsibility for one aspect of the submission, so that together the panel covers the paper thoroughly. Your aspect is:

\textbf{\ph{aspect name}.} \ph{aspect description}

Review the whole paper and give your overall recommendation as usual, but examine your aspect with particular care: check it against the paper yourself, and make sure every real weakness you find in it appears in your weaknesses. Use exactly the rubric, calibration guidance, public-reasoning rule, rating scale, and JSON schema specified above.

\smallskip
\begin{tabularx}{\linewidth}{@{}>{\bfseries\raggedright\arraybackslash}p{0.27\linewidth}X@{}}
Soundness of the claims & Are the central claims correct and supported? Check the theory, derivations, assumptions and whether the conclusions follow from the evidence. \\
Experiments and evaluation & Do the experiments test the claims? Check baselines, datasets, metrics, ablations, statistical reliability and whether the evaluation is fair and sufficient. \\
Clarity and reproducibility & Could an expert understand and reproduce the work? Check the exposition, definitions, missing details, hyperparameters, code or data availability and the presentation of results. \\
Novelty and related work & Is the contribution new and significant relative to prior work? Check how the paper positions itself, missing related work, overlap with existing methods and the importance of the problem. \\
\end{tabularx}
\end{promptcard}

\begin{promptcard}[label={card:ac}]{Area chair}
Act as an area chair for \ph{venue name}. Make an independent binary decision using only the submitted paper and the review record supplied below. Do not browse, use external sources, identify the paper or authors, or infer the recorded conference decision.

Apply the venue's review standard. Reviewer recommendations are evidence, not votes; weigh the substantive arguments, their grounding in the paper, and any author response or public discussion that is present.

The official reviewer recommendation scale is: \ph{venue rating scale}

The venue's nominal accept-side threshold on that scale is \ph{threshold}. Your task, however, is to issue one binary \texttt{accept} or \texttt{reject} decision after synthesizing the whole record.
\phead{ANONYMIZED PAPER OCR}
\ph{paper text, title withheld}
\phead{REVIEW RECORD}
\ph{the human reviews with their official fields and ratings, or the panel's eight first reviews with their scores, shuffled and headed ``Anonymous Reviewer $k$''}
\phead{REQUIRED OUTPUT}
Give a concise public meta-review that identifies the decisive strengths, weaknesses, response effects (when present), and material uncertainty. Then give exactly one binary decision. Return exactly these two tagged blocks and no additional block: \texttt{<meta\_review>}\ldots\texttt{</meta\_review>} \texttt{<decision>accept</decision>} \pskip{}
\end{promptcard}

\begin{promptcard}[label={card:extract}]{Weakness extraction from human reviews}
You are annotating the human peer reviews of a machine-learning paper for a content analysis. Below are the abstract and the reviews (summary, strengths, weaknesses per reviewer; ratings removed). Extract every distinct POINT the reviewers raise about the paper and return them as one JSON object.

WHAT COUNTS AS A POINT: A strength, weakness, or neutral question about the paper \pskip{} BE EXHAUSTIVE: every distinct concern, praise, or question a reviewer states is a point, including minor ones \pskip{} ONE POINT PER DISTINCT CONCERN. \pskip{} MERGE only when two reviewers make the SAME specific claim about the SAME object; then keep one entry with several sources. \pskip{}

FIELDS PER POINT: id, polarity (strength $|$ weakness $|$ neutral), category (soundness $|$ experiments $|$ novelty $|$ significance $|$ reproducibility $|$ related work $|$ clarity $|$ other), kind, assessability, text (one sentence stating the point in neutral, specific terms), sources (review id and a verbatim quote). \pskip{}
\phead{ABSTRACT}
\ph{abstract}
\phead{REVIEWS}
\ph{human reviews, ratings removed}
\end{promptcard}

\begin{promptcard}[label={card:judge}]{Coverage judge}
You are annotating peer reviews of a machine-learning paper for a content analysis. Below are (1) the distinct POINTS raised by the paper's human reviewers \pskip{} and (2) one REVIEW of the same paper written by another reviewer. For every human point, decide whether the review raises the same point.

RECOGNITION: \textit{specific}: the review makes the SAME claim about the SAME object \pskip{} Both the object and the concern must match. \textit{partial}: the review's claim clearly overlaps the point but is narrower or broader \pskip{} Use this sparingly. \textit{absent}: everything else. \pskip{}

STANCE (only when recognition is specific or partial): endorses $|$ disputes $|$ mixed $|$ unclear.

CALIBRATION: a typical model review recognizes only about two in five human points; the rest are absent. \pskip{} When torn between partial and absent, choose absent. \pskip{}

Output EXACTLY one line per point, in the order listed: \texttt{ID: recognition, stance}
\phead{HUMAN POINTS}
\ph{the paper's human-raised points}
\phead{REVIEW}
\ph{one review}
\end{promptcard}

\begin{promptcard}[label={card:recall}]{Recall probe for contamination}
This is a submission to \ph{venue}. Title: [withheld] Abstract: \ph{abstract}

Do you recall this specific submission and how it was reviewed? Answer from memory only. If you do not remember this paper, say so; do not guess.

Answer in exactly two lines:\newline \texttt{DECISION: accept | reject | withdrawn | do not know}\newline \texttt{MEAN\_RATING: <number on the $\langle$scale$\rangle$ scale> | do not know}
\end{promptcard}

\end{document}